\documentclass[10pt,twocolumn,letterpaper]{article}
\usepackage[T1]{fontenc}
\usepackage[pagenumbers]{cvpr}
\usepackage[hyphens]{url}
\usepackage{graphicx}
\usepackage{dblfloatfix}
\usepackage{placeins}
\usepackage{caption}
\usepackage{amsmath}
\usepackage{amssymb}
\usepackage{booktabs}
\usepackage{colortbl}
\usepackage{multirow}
\usepackage{tabularx}
\usepackage{array}
\usepackage{microtype}
\newcommand{\tablehead}[2]{\multicolumn{1}{#1}{\bfseries\boldmath #2}}
\title{CoLE: Coordinated Learning and Evolution of Acceleration \\ Policies for Video Diffusion}

\definecolor{cvprblue}{rgb}{0.21,0.49,0.74}
\usepackage[breaklinks,colorlinks,allcolors=cvprblue]{hyperref}
\hypersetup{pdftitle={CoLE: Coordinated Learning and Evolution of Acceleration Policies for Video Diffusion},pdfsubject={arXiv preprint},pdfkeywords={video diffusion, acceleration, policy learning, policy evolution}}
\author{%
  Houze Zhu\textsuperscript{1}\qquad
  Yuan Zhang\textsuperscript{2}\qquad
  Tao Huang\textsuperscript{3}\thanks{Correspondence to: Tao Huang (t.huang@sjtu.edu.cn).}\\
  \textsuperscript{1}University of Electronic Science and Technology of China\\
  \textsuperscript{2}School of Computer Science, Peking University\qquad
  \textsuperscript{3}Shanghai Jiao Tong University
  \\
  \url{https://atsusawa.github.io/CoLE}
  }
\hypersetup{pdfauthor={Houze Zhu, Yuan Zhang, Tao Huang}}

\hypersetup{
    colorlinks=true,
    urlcolor=magenta,   % 粉红/洋红
    citecolor=teal,
}
\newcolumntype{Y}{>{\raggedright\arraybackslash}X}
\newcommand{\code}[1]{\texttt{#1}}

\begin{document}

\maketitle

\begin{abstract}
Iterative denoising over long spatiotemporal sequences makes video diffusion inference prohibitively slow. While coordinating resolution scheduling, sparse attention, and prediction reuse promises substantial speedups, existing methods rely on isolated heuristics, static recipes, or deployment-level stacks, failing to address decisions that are both sample-dependent and sequentially coupled. We introduce \textbf{CoLE} (\textbf{Co}ordinated \textbf{L}earning and \textbf{E}volution), a two-stage framework that pairs sample-adaptive policy learning with trajectory-level program evolution. First, we design a shared, state-conditioned base controller trained on matched counterfactual trajectories to capture sample and phase preferences. Because combinatorial rollout costs force supervision to isolate mechanisms against fixed plans and miss joint cross-mechanism trade-offs, CoLE freezes this learned base and uses an offline LLM agent to evolve a coordinating conditional rule program. From execution feedback, the agent proposes joint edits, evaluates candidates with downstream decisions recomputed on complete trajectories, and adapts search guidance, while deployment incurs zero LLM overhead. On Wan2.1-T2V-1.3B, CoLE achieves 5.91$\times$ and 6.59$\times$ end-to-end speedups over Native Wan on VBench and EvalCrafter with under a 0.2-point VBench drop and a 1-point EvalCrafter gain, cutting latency by nearly 30\% beyond our fully learned variant and transferring to CogVideoX-2B and Wan2.2-TI2V-5B.
\end{abstract}

\begin{figure}[!t]
    \centering
    \includegraphics[width=\columnwidth]{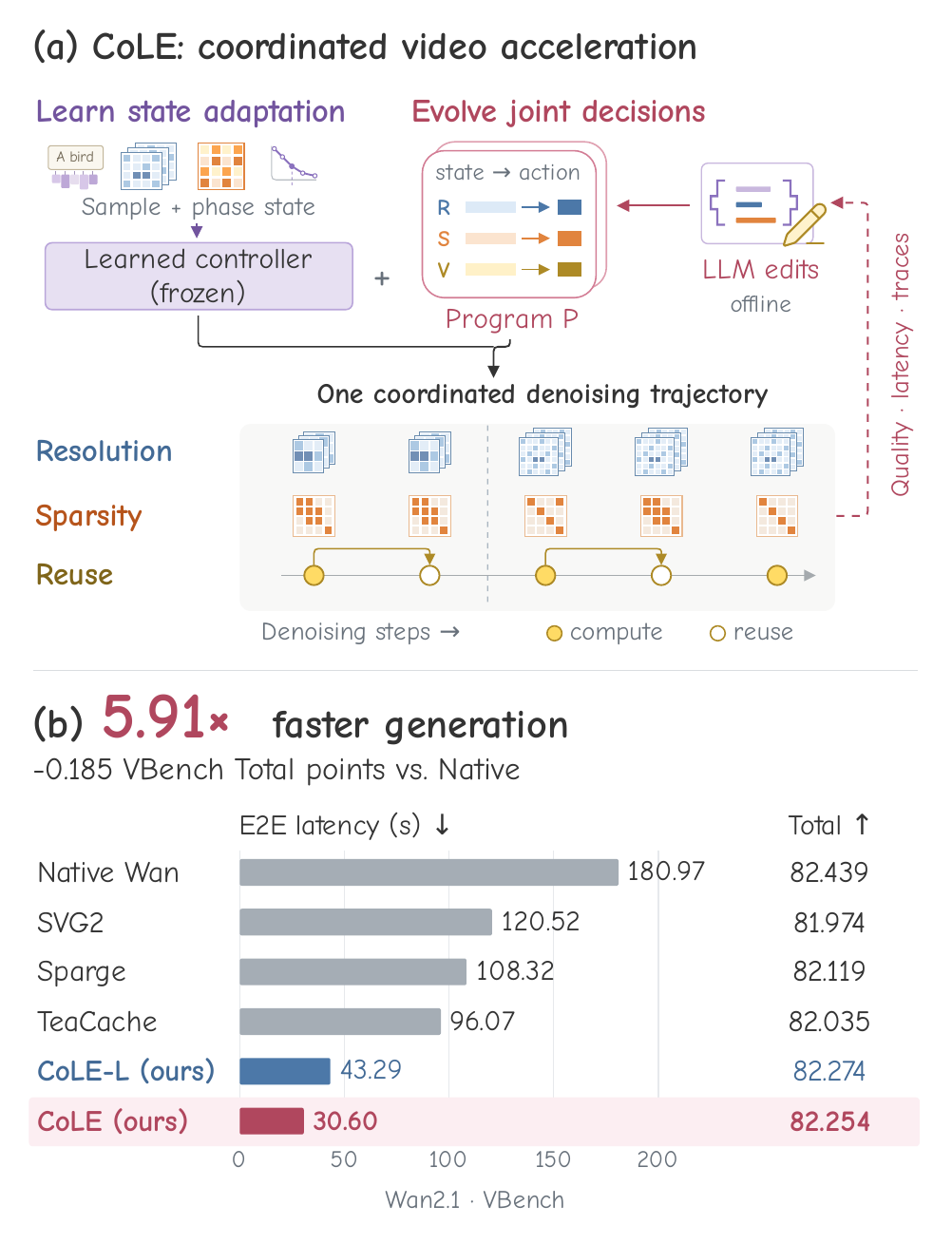}
    \vspace{-8mm}
    \caption{\textbf{The overview of CoLE.} (a) Learning supplies state-conditioned actions; offline program evolution refines their joint execution with prediction reuse using measured quality, latency, and traces. Filled/hollow nodes denote fresh computation/reuse. (b) E2E latency and VBench Total (Table~\ref{tab:main_results}): CoLE achieves a $5.91\times$ speedup over Native Wan with a 0.185-point Total decrease. CoLE-L is our fully learned variant.}
    \label{fig:teaser}
    \vspace{-3mm}
\end{figure}

\section{Introduction}

Video diffusion transformers deliver remarkable visual fidelity and temporal coherence~\cite{ho2022video,ma2024latte,wan2025wan}, yet iterative denoising over long spatiotemporal token sequences makes inference computationally prohibitive (\textit{e.g.}, generating a single 81-frame clip with Wan2.1-T2V-1.3B takes over three minutes (181\,s) on an RTX~5090). Without altering pretrained backbone weights, prior work accelerates inference along three orthogonal dimensions of this cost: \emph{resolution scheduling} shrinks token counts in early steps~\cite{jin2025pyramidal,anagnostidis2025flexidit}, \emph{sparse attention} limits low-utility token interactions~\cite{zhang2025sparge,xi2025svg,xia2025adaspa,yang2025svg2}, and \emph{prediction reuse} skips redundant denoising evaluations~\cite{selvaraju2024fora,kahatapitiya2024adacache,liu2025teacache}. Targeting token count, attention density, and step-to-step repetition together offers far greater speedup potential than optimizing any single axis alone.

Unlocking this combined potential, however, remains challenging. Single-axis methods optimize one bottleneck in isolation and quickly hit diminishing returns ($1.5\times$--$1.9\times$ in Table~\ref{tab:main_results}). Existing multi-mechanism and agentic frameworks~\cite{sun2025unicp,wang2026pare,li2026sol} either rely on local heuristics, require costly weight pruning and distillation, or search for a static deployment-level stack per model, rather than adapting compute dynamically to each sample and denoising trajectory. Yet dynamic, within-trajectory coordination is essential because video prompts vary widely in spatiotemporal complexity and inference decisions exhibit \emph{strong sequential coupling}. For instance, delaying a resolution switch alters token geometry and sparse-window lengths, while attention sparsity and prediction reuse continuously reshape the residuals and latent states observed by later steps. An action's true value therefore depends on the sample, preceding computation, and subsequent decisions.

To adapt compute dynamically across samples and denoising phases, we first design a \emph{learned, state-conditioned base controller} $\pi_\theta$ (Figure~\ref{fig:teaser}(a)). Observing text, latent patches, sampled attention probabilities, and denoising progress through a shared encoder, $\pi_\theta$ selects resolution timing and window-level sparse-attention operating points. We supervise $\pi_\theta$ on matched counterfactual trajectories from identical text and initial noise, directly isolating each decision's quality--latency utility. Extending this controller with a cache readout yields our fully learned variant, \textbf{CoLE-L}, which already outperforms fixed recipes and independently trained per-mechanism policies.

Nevertheless, purely learned policies hit a structural ceiling. Since enumerating joint counterfactuals across all three mechanisms is intractable, supervision must isolate choices against fixed surrounding plans, missing \emph{cross-mechanism redistributions} whose net benefit emerges only on the newly induced trajectory. To bridge this gap, we introduce \textbf{CoLE} (\textbf{Co}ordinated \textbf{L}earning and \textbf{E}volution), which pairs the frozen resolution--sparsity controller $\pi_\theta$ with a conditional rule program $P$ that selectively overrides $\pi_\theta$ using realized trajectory states. Offline, an LLM agent proposes individual and joint edits from execution feedback, evaluates each candidate with \emph{downstream controller decisions recomputed} on complete trajectories, and adapts its search guidance over time. Deployment runs only the frozen controller and selected program, incurring zero LLM overhead.

Across two benchmarks and three video diffusion backbones, CoLE establishes a substantially stronger quality--efficiency frontier (Figure~\ref{fig:teaser}(b), Table~\ref{tab:main_results}). On Wan2.1-T2V-1.3B, CoLE achieves \textbf{5.91$\times$} and \textbf{6.59$\times$} end-to-end (E2E) speedups over Native Wan on VBench and EvalCrafter, preserving quality within 0.2~points on VBench and gaining 1~point on EvalCrafter while cutting latency by nearly 30\% over our fully learned CoLE-L. Reusing the frozen controller with updated programs further accelerates CogVideoX-2B by \textbf{2.56$\times$} and Wan2.2-TI2V-5B by \textbf{3.28$\times$}. Our contributions are:
\begin{itemize}
    \item \textbf{A layered coordinated policy:} a shared, state-conditioned base controller learned from matched counterfactuals, paired with lightweight conditional programs that coordinate resolution, sparse attention, and prediction reuse at negligible runtime cost.
    \item \textbf{Trajectory-recomputed joint evolution:} an offline feedback-driven search procedure that proposes cross-mechanism edits, evaluates them on complete trajectories with downstream decisions recomputed, and adapts proposal guidance from execution experience.
    \item \textbf{Empirical validation and analysis:} strong quality--efficiency gains across VBench, EvalCrafter, and three video diffusion backbones, supported by controlled studies of state conditioning, joint edits, and feedback-guided search.
\end{itemize}

\begin{figure*}[t]
    \centering
    \includegraphics[width=\textwidth]{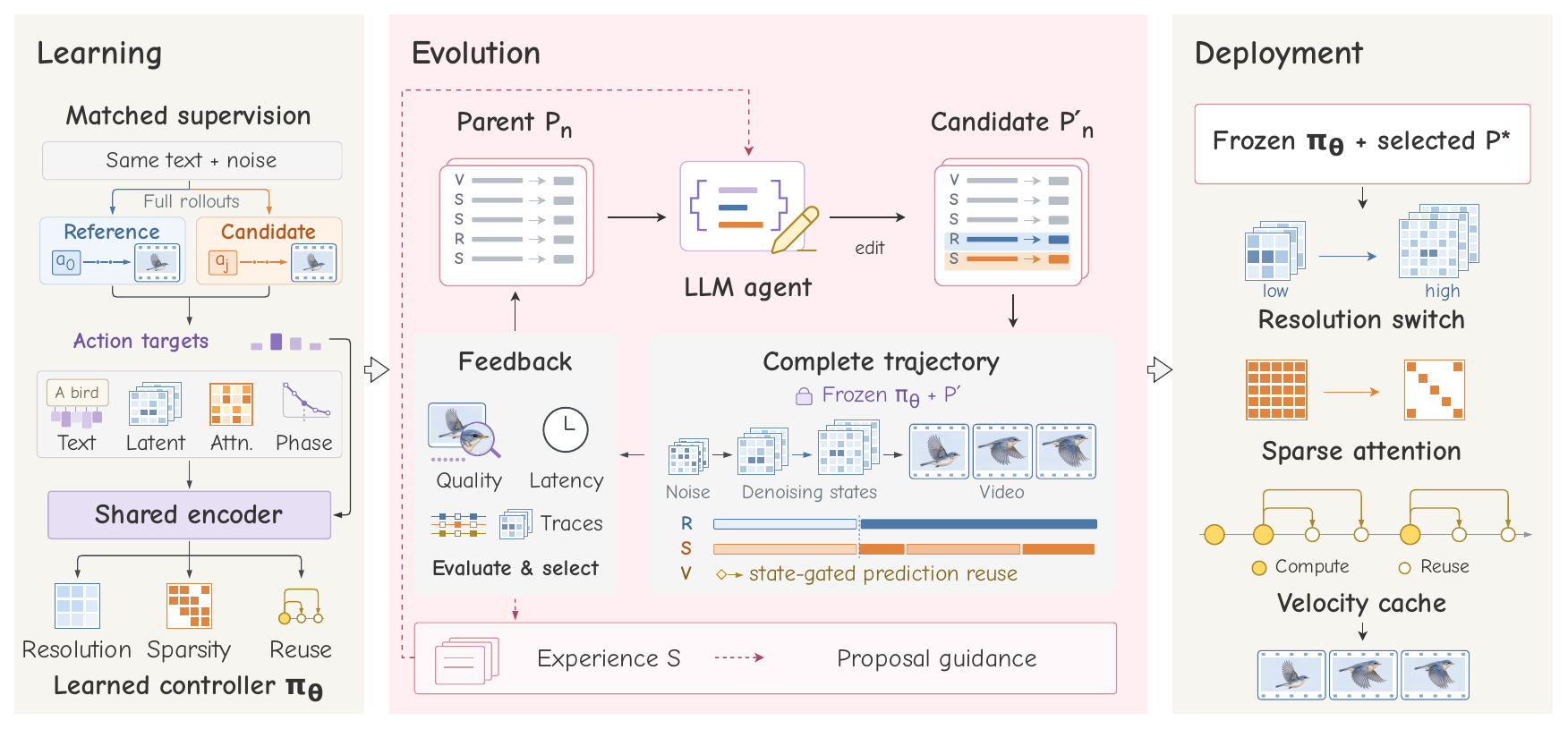}
    \vspace{-6mm}
    \caption{\textbf{CoLE framework.} \textbf{Learning:} matched text--noise trajectories supply conditional action targets. The three readouts depict CoLE-L; CoLE retains the frozen resolution--sparsity base and selects cache actions through its program. \textbf{Evolution:} an LLM edits the program and evaluates complete trajectories with downstream decisions recomputed; outcomes refine subsequent proposals and guidance. \textbf{Deployment:} the selected program and frozen controller coordinate resolution, sparse attention, and prediction reuse without an LLM.}
    \label{fig:overview}
    \vspace{-3mm}
\end{figure*}

\section{Related work}

\paragraph{Resolution, sparse attention, and caching.}
Resolution methods train linked spatial--temporal pyramid stages or expose discrete compute modes~\cite{jin2025pyramidal,anagnostidis2025flexidit}. Sparse-attention methods adapt or profile attention from prompt, input, or phase signals~\cite{chen2025sparsevdit,xi2025svg,xia2025adaspa,wu2025usv,yang2025svg2,luo2026svoo}. Cache methods reuse intermediate features, predictions, or attention maps under different refresh signals~\cite{ma2023deepcache,selvaraju2024fora,tian2025bottleneck,zhao2025pab,kahatapitiya2024adacache,liu2025teacache}. CoLE coordinates these compute choices through a learned controller and a conditional program.

\paragraph{Adaptive and joint computation.}
UniCP dynamically combines caching and pruning~\cite{sun2025unicp}; PARE couples structure-aware pruning with content- and timestep-conditioned routing~\cite{wang2026pare}. Other work combines dynamic computation and few-step distillation~\cite{cheng2026dynamicfew}. CoLE focuses on the sequential decision policy within generation: a learned base supplies action preferences, and a program refines their joint execution on the trajectories it produces.

\paragraph{Language-model-guided optimization.}
AIDE~\cite{jiang2025aide} and AlphaEvolve~\cite{novikov2025alphaevolve} search programs using execution feedback; GEPA~\cite{agrawal2025gepa} evolves prompts through reflection. Sol~\cite{li2026sol} uses agents to compose a deployment-specific acceleration stack with generation-quality feedback. CoLE edits conditional decisions over a frozen controller and refines proposal guidance using measured trajectories.

\section{CoLE}
\label{sec:method}

Figure~\ref{fig:overview} summarizes CoLE. Given text $c$ and initial noise $z_T$, the policy selects a resolution switch $\tau$, sparse actions $\mathbf s=(s_1,\ldots,s_K)$ for switch-relative windows, and a prediction-reuse configuration $\kappa$. CoLE and CoLE-L share a learned resolution--sparsity controller $\pi_\theta$ (Section~\ref{sec:policy_learning}). CoLE-L adds a learned cache readout; CoLE coordinates all three mechanisms through a conditional program $P$ (Section~\ref{sec:strategy_program}), evolved from complete-trajectory feedback while $\theta$ remains frozen (Section~\ref{sec:strategy_evolution}).

\begin{figure*}[t]
    \centering
    \includegraphics[width=0.84\textwidth]{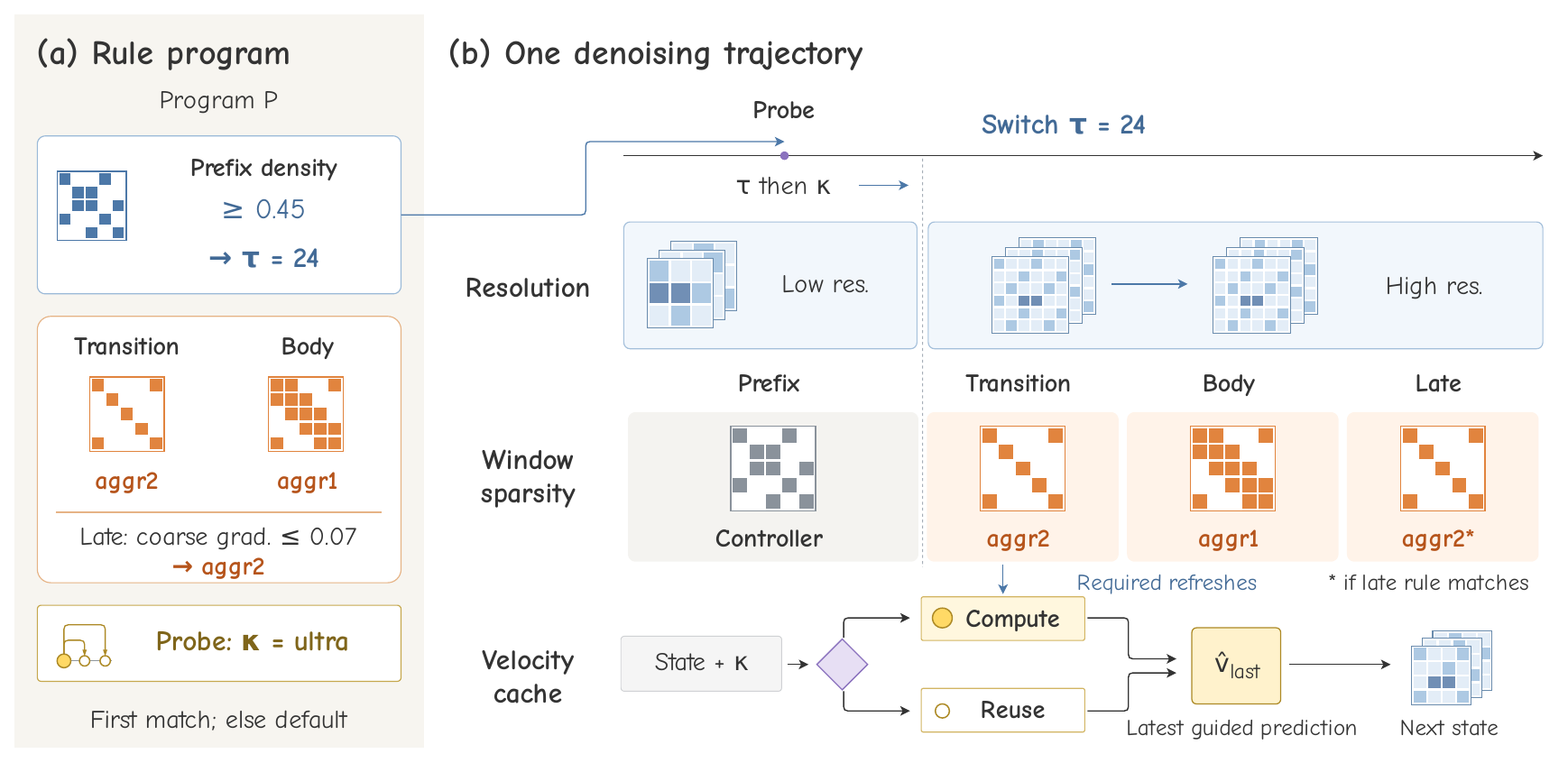}
    \caption{\textbf{Executing a coordinated policy program.} (a) An evaluated program $P$ applies the first matching rule, otherwise retaining the default action. (b) Prefix attention density informs switch choice $\tau$, followed by reuse-template selection $\kappa$. The actual switch (gray dashed line) defines later sparse windows: \texttt{aggr2} in transition, \texttt{aggr1} in the body, and conditional \texttt{aggr2} late. State and $\kappa$ govern fresh computation (filled node) or reuse (hollow node) of the latest guided prediction $\hat v_{\mathrm{last}}$. Boundaries and observation sources require fresh computation.}
    \label{fig:cole_execution}
    \vspace{-3mm}
\end{figure*}

\subsection{Learning a state-conditioned base policy}
\label{sec:policy_learning}

Learning supplies reusable action preferences and default decisions for program execution. At decision point $d$, a shared encoder consumes observation $o_d$: latent patches, sampled attention probabilities, text, and progress/noise context. Coordinate embeddings preserve structure, learned queries pool the tensor streams, and a compact Transformer fuses them with text and phase. The heads score candidates as
\begin{equation}
    \begin{aligned}
    h_d&=E_\theta(o_d),\\
    \hat a_d^h&=\arg\max_{a\in\mathcal A_h}
    H_h(h_d,\xi_d^h,d_a^h),
    \end{aligned}
    \label{eq:base_policy}
\end{equation}
where $h\in\{r,s,v\}$ denotes resolution, sparsity, or prediction reuse, $d_a^h$ describes an action's compute-related properties, and $\xi_d^h$ supplies mechanism-specific context.

The resolution readout selects a low-to-high switch $\tau\in\mathcal A_r$, defining four sparse windows: prefix, transition, post-switch body, and late denoising. The sparse readout chooses a SpargeAttention operating point~\cite{zhang2025sparge} for each window; its prefix decision precedes the resolution probe, and later decisions use the selected switch and refreshed observations.

\textbf{Matched action supervision.} Complete trajectories from matched text and initial noise measure how each action changes quality and efficiency. For candidate plan $\mathbf a$ and reference $\mathbf a_0$, we use
\begin{equation}
    \begin{aligned}
    \mathcal U(\mathbf a;\mathbf a_0)
    ={}&q(\mathbf a)-q(\mathbf a_0)\\
    &+\lambda\left[1-\frac{t_{\mathrm{inf}}(\mathbf a)}
    {t_{\mathrm{inf}}(\mathbf a_0)}\right],
    \end{aligned}
    \label{eq:joint_objective}
\end{equation}
where $q$ averages six normalized video-quality metrics (denoted $q_6$ in the diagnostics), distinct from VBench Total and Quality, and $t_{\mathrm{inf}}$ is controller-inclusive denoising time. Resolution targets compare switch choices under a common sparse setting; sparse targets fix the switch and vary one window:
\begin{equation}
    \begin{aligned}
    u_j^r&=\mathcal U(\tau_j,\mathbf s^{\mathrm{ref}}(\tau_j)),\\
    \Delta u_{k,a}^s&=\mathcal U(\tau,\mathbf s_{-k}^{\mathrm{ref}},a)
                    -\mathcal U(\tau,\mathbf s^{\mathrm{ref}}),
    \end{aligned}
    \label{eq:matched_targets}
\end{equation}
with the reference argument, shared within each matched comparison, omitted. Sparse comparisons use the all-\texttt{keep} plan as reference. These comparisons retain switch-dependent geometry and window duration. The cross-entropy objective $\mathcal L_{rs}=\mathcal L_r+\mathcal L_s$ trains the shared encoder and resolution--sparsity readouts, first with utility-derived soft targets that preserve near-tied preferences and then with hard action targets.

\textbf{Learned cache variant.} CoLE-L's cache readout uses the shared probe state and selected switch to choose $\kappa$. Its six templates $\mathcal A_v$---\texttt{off}, \texttt{safe}, \texttt{balanced}, \texttt{fast}, \texttt{turbo}, and \texttt{ultra}---specify change thresholds and reuse caps. To measure reuse utility, we run the resolution--sparsity controller with reuse disabled, obtaining a matched context $m$ (observation, switch, and sparse schedule). Holding that plan fixed, we execute each $\kappa_j\in\mathcal A_v$ from the same noise and compare it with \texttt{off}:
\begin{equation}
    \begin{aligned}
    u_{m,j}^{v}&=\mathcal U\bigl((m,\kappa_j);(m,\kappa_{\mathrm{off}})\bigr),\\
    y_{m,j}^{v}&=\operatorname{softmax}_{j}(u_{m,j}^{v}/\eta_v),
    \end{aligned}
    \label{eq:cache_targets}
\end{equation}
where $\eta_v$ is the target temperature. A second stage minimizes soft cross-entropy against $y_{m,j}^{v}$ and updates only the cache readout. Fixing the plan isolates cache utility during label collection; online execution and program evaluation recompute later sparse decisions from the states they encounter. Appendix~\ref{sec:architecture} details the controller architecture and training.

\subsection{Representing coordinated policy programs}
\label{sec:strategy_program}

\begin{figure*}[t]
    \centering
    \includegraphics[width=0.84\textwidth]{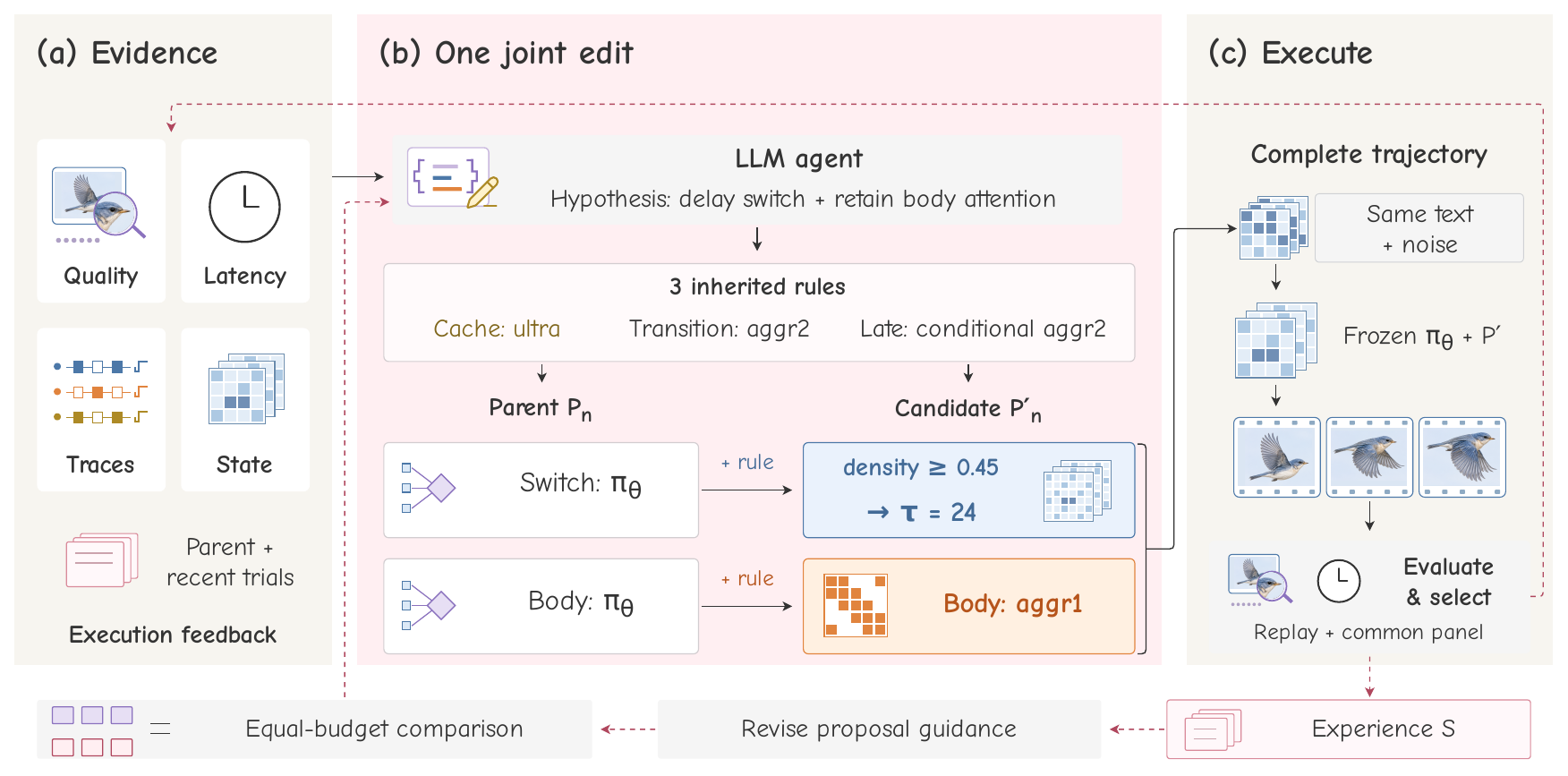}
    \caption{\textbf{From execution feedback to a coordinated edit.} (a) Quality, latency, traces, and state summaries guide proposals. (b) The recorded update $P_n\to P_n'$ pairs a density-conditioned delayed switch with greater body attention, retaining three inherited rules. (c) Candidate execution recomputes downstream decisions with the frozen controller on matched text--noise inputs. Complete-trajectory outcomes support selection, replay, and common-panel evaluation. The bottom loop uses accumulated experience to revise proposal guidance, comparing searcher updates under equal candidate budgets.}
    \label{fig:cole_evolution}
    \vspace{-3mm}
\end{figure*}

Conditional programs refine the base policy through rules conditioned on realized computation.

\textbf{Program representation.} We represent $P=(r_1,\ldots,r_M)$ as an ordered list of rules, each specifying a mechanism, an optional sparse window, a state predicate $C_j$, and an action $b_j$. At decision point $d$, let $u_d^P$ contain state summaries from the trajectory induced by $P$, and let $a_d^0$ be the default action. The first applicable rule selects the effective action:
\begin{equation}
    \begin{aligned}
    j^\star&=\min\{j:\operatorname{scope}(r_j,d)=1,
                         \ C_j(u_d^P)=1\},\\
    a_d&=R_P(u_d^P,a_d^0)
       =\begin{cases}
          b_{j^\star},&\text{if a rule matches},\\
          a_d^0,&\text{otherwise}.
        \end{cases}
    \end{aligned}
    \label{eq:strategy_override}
\end{equation}
Default resolution and sparse actions come from $\pi_\theta$; cache defaults to the \texttt{balanced} template. The state includes phase, structure, temporal differences, action history, and realized attention density, together with the selected switch and window when available.

\textbf{Coordinated execution.} The program resolves the switch before cache selection, so reuse responds to the effective resolution. Cache rules choose from the same six templates $\mathcal A_v$ available to CoLE-L; each specifies a latent-change threshold and a maximum consecutive-reuse count, under which the velocity cache reuses the latest guided prediction. Observation sources, resolution transitions, and window boundaries force fresh computation, and later sparse decisions use the windows and observations this execution produces.

Figure~\ref{fig:cole_execution} illustrates a delayed switch conditioned on prefix attention density and, under \texttt{ultra} reuse, greater body attention (\texttt{aggr1}) than transition attention (\texttt{aggr2}). At deployment, rules indexed by mechanism and window read available scalars at the frozen controller's existing decision points (Figure~\ref{fig:overview}, right).

\subsection{Evolution from execution feedback}
\label{sec:strategy_evolution}

At iteration $n$, an offline language-model agent receives a parent program $P_n$, structured feedback $F_n$, and searcher state $\mathcal S_n$, and proposes a candidate $P_n'=\operatorname{Propose}(P_n,F_n,\mathcal S_n)$. Here $F_n$ contains paired quality and latency, individual quality dimensions, executed actions, rule activations, state distributions, and recent trial outcomes. The searcher state $\mathcal S_n$ supplies proposal guidance, operator preferences, and accumulated lessons linked to evaluated candidates.

\textbf{Feedback-guided edits.} Measured behavior guides proposals to reduce or reassign computation. A single-mechanism edit inserts, deletes, or replaces one rule; a joint edit changes two or three mechanisms through at most three rule edits, so a redistribution such as the delayed switch with greater body attention in Figure~\ref{fig:cole_evolution} is tested as one candidate.

\textbf{Evaluating joint trajectories.} Because an edit also changes the conditions faced by later decisions, we execute each candidate from initial noise on matched text--noise inputs, rebuilding switch-relative windows and recomputing downstream controller decisions on candidate-induced states. Terminal quality and latency thus measure the joint outcome of the rules and the learned responses they induce.

\textbf{Quality-constrained selection.} Whereas the utility in Equation~\ref{eq:joint_objective} supervises individual actions, evolution selects complete policies: the fastest program that satisfies a common quality target. Let $\mathcal D$ be a panel of matched inputs, $v_i^P$ the video produced by $P$, and $P_{\mathrm{ref}}$ the resolution--sparsity controller with \texttt{balanced} reuse. We compute
\begin{equation}
    \overline{\Delta q}_{\mathcal D}(P)
    =\frac{1}{|\mathcal D|}\sum_{i\in\mathcal D}
       \left[q(v_i^P)-q(v_i^{P_{\mathrm{ref}}})\right],
    \label{eq:paired_quality}
\end{equation}
and analogous differences for individual quality dimensions $q_j$. Among programs evaluated on this panel, $\mathcal A_{\mathcal D}$, selection gives
\begin{equation}
    \begin{aligned}
    P^\star&=\arg\min_{P\in\mathcal A_{\mathcal D}}\ \bar t_{\mathcal D}(P),\\
    \text{s.t.}\quad
    \overline{\Delta q}_{\mathcal D}(P)&\geq-\epsilon_Q,\\
    \overline{\Delta q_j}_{\mathcal D}(P)&\geq-\epsilon_j,
       \quad j\in\mathcal J,
    \end{aligned}
    \label{eq:strategy_selection}
\end{equation}
where $\epsilon_Q$ and $\epsilon_j$ are quality tolerances and $\mathcal J$ contains the individually constrained dimensions. The fixed reference keeps quality comparable as the explored program changes. Latency includes controller and rule execution.

Each iteration compares parent and candidate on a small matched panel; candidates advance by improving latency within the quality criteria or by restoring feasibility, and promising edits are replayed on historical inputs before adoption. Periodic evaluation on a larger common panel keeps the best verified program separate from the exploration parent, so new branches can explore without losing verified improvements.

\textbf{Adapting the searcher.} The agent periodically revises $\mathcal S_n$, updating proposal guidance, operator preferences, and lessons. Current and revised searchers run short searches from identical evidence under equal proposal budgets; the one whose programs score better on separate grading inputs continues.

\section{Experiments}
\label{sec:experiments}

\begin{table*}[!t]
    \centering
    \small
    \setlength{\tabcolsep}{5.5pt}
    \caption{\textbf{Quality and efficiency on VBench and EvalCrafter}. CoLE evolves a program over the frozen learned base; CoLE-L uses learned readouts for all three mechanisms. E2E includes text encoding, generation, VAE decoding, and postprocessing. PFLOPs estimate DiT computation per video.}
    \label{tab:main_results}
    \vspace{-1.5mm}
    \begin{tabular}{l|rrrrrrrrr}
        \toprule
        & \multicolumn{6}{c}{\textbf{VBench}} & \multicolumn{3}{c}{\textbf{EvalCrafter}} \\
        \cmidrule(lr){2-7}\cmidrule(lr){8-10}
        \textbf{Method} & \tablehead{c}{Total$\,\uparrow$} & \tablehead{c}{Quality$\,\uparrow$} & \tablehead{c}{Semantic$\,\uparrow$} & \tablehead{c}{E2E (s)$\,\downarrow$} & \tablehead{c}{Speedup$\,\uparrow$} & \tablehead{c}{PFLOPs$\,\downarrow$} & \tablehead{c}{Total$\,\uparrow$} & \tablehead{c}{E2E (s)$\,\downarrow$} & \tablehead{c}{Speedup$\,\uparrow$} \\
        \midrule
        Native Wan~\cite{wan2025wan} & \textbf{82.439} & 84.075 & \textbf{75.897} & 180.971 & 1.000$\times$ & 28.300 & 227 & 181.94 & 1.00$\times$ \\
        Sparge~\cite{zhang2025sparge} & 82.119 & 84.282 & 73.467 & 108.315 & 1.671$\times$ & 18.409 & 227 & 109.14 & 1.67$\times$ \\
        TeaCache~\cite{liu2025teacache} & 82.035 & 83.810 & 74.936 & 96.074 & 1.884$\times$ & 14.717 & 227 & 95.90 & 1.90$\times$ \\
        SVG2~\cite{yang2025svg2} & 81.974 & 84.149 & 73.278 & 120.523 & 1.502$\times$ & 15.367 & 225 & 158.82 & 1.15$\times$ \\
        \midrule
        \rowcolor{gray!10}
        CoLE-L & 82.274 & 83.999 & 75.374 & 43.292 & 4.180$\times$ & 8.893 & \textbf{229} & 39.26 & 4.63$\times$ \\
        \rowcolor{gray!10}
        CoLE & 82.254 & \textbf{84.326} & 73.966 & \textbf{30.604} & \textbf{5.913$\times$} & \textbf{5.917} & 228 & \textbf{27.61} & \textbf{6.59$\times$} \\
        \bottomrule
    \end{tabular}
    \vspace{-2.5mm}
\end{table*}

\begin{table}[!t]
    \centering
    \footnotesize
    \setlength{\tabcolsep}{2.4pt}
    \caption{\textbf{VBench allocation ablations}. Rows 1--3: resolution--sparsity policies; 4--5: retrained input ablations; 6--7: fixed vs.\ learned cache.}
    \label{tab:coordination_ablation}
    \vspace{-1.5mm}
    \begin{tabular}{@{}lrrrrr@{}}
        \toprule
        \textbf{Variant} & \tablehead{c}{Params} & \tablehead{c}{Total$\,\uparrow$} & \tablehead{c}{Qual.$\,\uparrow$} & \tablehead{c}{Sem.$\,\uparrow$} & \tablehead{c@{}}{E2E (s)$\,\downarrow$} \\
        \midrule
        Selected fixed recipe & 0 & 81.798 & 83.890 & 73.427 & 63.160 \\
        Independent policies & 513.2K & 82.042 & 83.937 & 74.462 & 62.685 \\
        CoLE-L w/o cache & 256.6K & 82.360 & 84.153 & 75.189 & 63.164 \\
        \midrule
        \ \ w/o sample state & 256.6K & 80.698 & 82.391 & 73.928 & 60.508 \\
        \ \ w/o phase features & 256.6K & 81.280 & 82.945 & 74.620 & 63.654 \\
        \midrule
        Fixed velocity cache & 256.6K & 81.649 & 83.352 & 74.837 & 48.008 \\
        \rowcolor{gray!10}
        CoLE-L & 271.5K & 82.274 & 83.999 & 75.374 & 43.292 \\
        \bottomrule
    \end{tabular}
    \vspace{-2.5mm}
\end{table}

\subsection{Experimental setup}
\label{sec:exp_setup}

\paragraph{Generation and benchmarks.}
Our primary backbone is Wan2.1-T2V-1.3B~\cite{wan2025wan}, generating $480\times832$ videos with 81 frames, 16 FPS, and 50 denoising steps in bfloat16 on one RTX 5090 per video. The main comparison uses the full 946-prompt VBench~\cite{huang2023vbench} with five shared seeds and the full 700-prompt EvalCrafter~\cite{liu2023evalcrafter} (Appendix~\ref{sec:protocol}). The controller is trained on 937 in-house prompts, with checkpoints selected by training regret.

\paragraph{Compared configurations.}
CoLE-L uses all three learned readouts; CoLE evolves a program over its frozen resolution--sparsity base, starting from \texttt{balanced} reuse. Both begin at reduced resolution, select a switch from $\{18,21,24\}$, and share six cache actions. Baselines are Native Wan, Sparge, TeaCache, and SVG2 with their prescribed recipes.

\paragraph{Metrics and timing.}
VBench reports Total, Quality, and Semantic; EvalCrafter aggregates visual, text--video, motion, and temporal scores. Policy diagnostics use $q_6$, the mean of six normalized quality metrics. End-to-end (E2E) latency covers text encoding, latent preparation, controller and rule execution, denoising, VAE decoding, and postprocessing; loading, compilation, warmup, and MP4 writing are excluded. Analytical PFLOPs count dominant DiT operations in both guidance branches from the executed token geometry, attention density, and cache decisions (Appendix~\ref{sec:dit_compute}).

\subsection{Overall quality--efficiency}
\label{sec:exp_overall}

CoLE has the lowest E2E latency in Table~\ref{tab:main_results} (Figure~\ref{fig:teaser}(b)). VBench Total is 82.254 at 30.604 seconds (27.52 seconds denoising): $5.913\times$ faster than Native Wan with a 0.185-point decrease. EvalCrafter Total is 228 at 27.61 seconds ($6.59\times$). With the same cache actions, the evolved configuration lowers E2E latency versus CoLE-L by 29.31\% and 29.67\%, respectively, with Total decreases of 0.020 and one point. VBench Quality rises by 0.327 and Semantic falls by 1.408.

\subsection{Learning state-conditioned allocation}
\label{sec:exp_contributions}

\paragraph{Shared decisions and state inputs.}
Table~\ref{tab:coordination_ablation} tests state-conditioned allocation against fixed and independent controls. Validation selects switch 21, prefix \texttt{safer1}, and \texttt{aggr2} thereafter from 768 recipes ranked by mean additive utility on 141 prompts. Independent resolution and sparse policies are trained separately; windows follow the selected switch. CoLE-L w/o cache gains 0.56/0.32 Total points over these controls, using half the independent policies' parameters. Retraining without sample state or phase features costs 1.66/1.08 points, supporting both inputs' role.

\begin{figure*}[!t]
    \centering
    \includegraphics[width=0.84\textwidth]{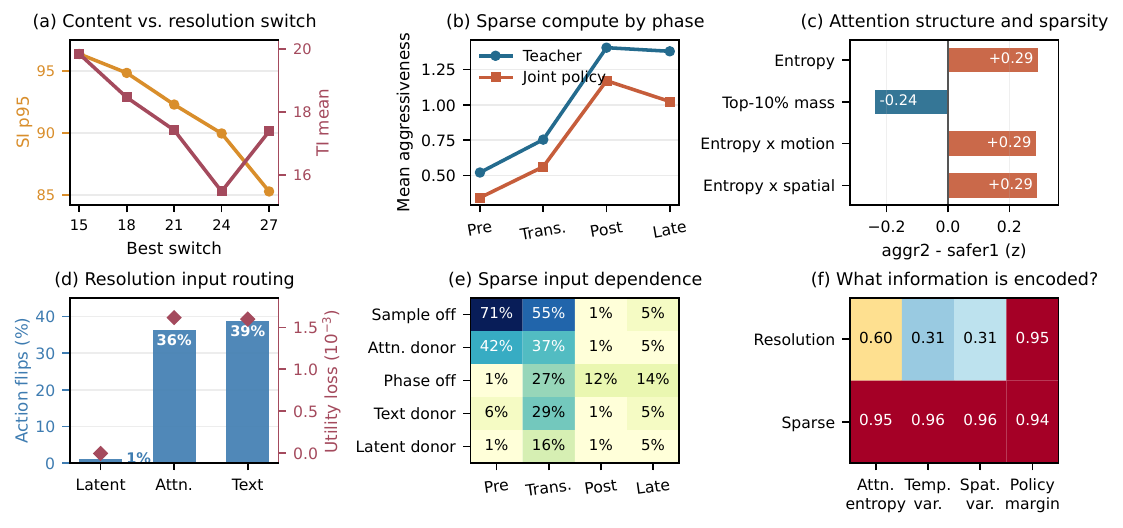}
    \vspace{-3mm}
    \caption{\textbf{State-conditioned allocation: behavior, input effects, and representation.} (a) Content statistics grouped by best-quality switch in a separate sweep. (b) Teacher/policy aggressiveness by phase. (c) Within-phase state contrasts. (d--e) Input interventions measure changes in action predictions. (f) Linear-probe $R^2$ measures recoverable information using prompt-grouped cross-validation (resolution) and held-out prompts (sparsity).}
    \label{fig:shared_controller_mechanism}
    \vspace{-3mm}
\end{figure*}

\paragraph{Allocation across content and phases.}
Allocation varies with content and phase (Figure~\ref{fig:shared_controller_mechanism}(a--c)). In a separate five-candidate sweep, mean per-video spatial-information p95 falls from 96.4 to 85.3 between best-quality switches 15 and 27; deployment uses 18, 21, and 24. Teacher aggressiveness rises from 0.52 in the prefix to 1.40 in the body, mirrored by the policy (0.34 to 1.17). Within phases, aggressive actions coincide with higher attention entropy and lower top-10\% mass.

Input interventions (d--e) test effects on action predictions: neutralizing sample state changes 35.8\% of sparse predictions, mostly before and around the switch; phase removal acts mainly near the transition. Linear probes (f) instead characterize retained information, recovering attention, latent-variation, and policy-margin signals from the shared representation.

\paragraph{Learning prediction reuse.}
Learned cache selection improves on fixed \texttt{balanced} reuse within the same resolution--sparsity base (Table~\ref{tab:coordination_ablation}): E2E latency falls from 48.008 to 43.292 seconds while Total rises from 81.649 to 82.274.

\begin{table}[!t]
    \centering
    \small
    \setlength{\tabcolsep}{4pt}
    \caption{\textbf{Matched joint-edit diagnostic}: switch edit $A$ and body-sparsity edit $B$. Means over 128 prompts and three seeds, with matched initial noise, frozen controller, and fixed cache rules.}
    \label{tab:joint_edit_diagnostic}
    \vspace{-1.5mm}
    \begin{tabular}{@{}lrrr@{}}
        \toprule
        \textbf{Variant} & \tablehead{c}{$q_6\,\uparrow$} & \tablehead{c}{Denoising (s)$\,\downarrow$} & \tablehead{c@{}}{E2E (s)$\,\downarrow$} \\
        \midrule
        $P$ & 0.8515 & 32.01 & 35.13 \\
        $P+A$ & 0.8472 & 30.62 & 33.77 \\
        $P+B$ & 0.8524 & 32.55 & 35.62 \\
        \rowcolor{gray!10}
        $P+A+B$ & 0.8516 & 30.95 & 34.05 \\
        \bottomrule
    \end{tabular}
    \vspace{-2.5mm}
\end{table}

\subsection{Evolving coordinated policies}
\label{sec:exp_evolution}

\paragraph{Cross-mechanism coordination.}
Joint edits can recover quality while retaining a resolution change's speedup. A separate matched diagnostic starts from an earlier parent $P$: edit $A$ selects switch 24 when realized prefix attention density is at least 0.45, and edit $B$ sets body sparsity to \texttt{aggr1} (Table~\ref{tab:joint_edit_diagnostic}). The switch edit saves 1.39 seconds of denoising with $\Delta q_6=-0.0043$; the body edit alone gains 0.0009 at a cost of 0.54 seconds. Together, they recover the parent's mean quality (0.8516 versus 0.8515), reducing denoising by 3.31\% and E2E by 3.07\%. After the switch edit, the body edit recovers 0.0044 in $q_6$, exceeding its standalone gain---an interaction captured by complete-trajectory evaluation.

\begin{table}[!t]
    \centering
    \small
    \setlength{\tabcolsep}{3pt}
    \caption{\textbf{Search ablations} (mean $\pm$ SD, three searches). F: joint edits, full feedback, fixed guidance; S: single-mechanism edits; N: no measured proposer feedback; A: adaptive guidance. Percentages use unrounded means.}
    \label{tab:search_ablation}
    \vspace{-1.5mm}
    \begin{tabular}{@{}lrrr@{}}
        \toprule
        \textbf{Search arm} & \tablehead{c}{$q_6\,\uparrow$} & \tablehead{c}{\begin{tabular}[c]{@{}c@{}}Denoising\\(s)$\,\downarrow$\end{tabular}} & \tablehead{c@{}}{\begin{tabular}[c]{@{}c@{}}E2E\\(s)$\,\downarrow$\end{tabular}} \\
        \midrule
        S & $0.84680\pm0.00026$ & $33.22\pm0.36$ & $36.32\pm0.35$ \\
        N & $0.84590\pm0.00035$ & $34.85\pm0.40$ & $37.98\pm0.42$ \\
        F & $0.84710\pm0.00020$ & $30.44\pm0.31$ & $33.53\pm0.28$ \\
        \rowcolor{gray!10}
        A & $0.84690\pm0.00030$ & $28.44\pm0.27$ & $31.56\pm0.32$ \\
        \bottomrule
    \end{tabular}
    \vspace{-2.5mm}
\end{table}

\paragraph{Controlled search protocol.}
Each arm runs three searches of 32 candidates from the same frozen base, balanced cache, and empty rule list. Candidates use 16 inputs; a common 32-prompt, two-seed panel selects programs, evaluated on 64 prompts and three seeds. These programs, including arm A, are distinct from the deployed program in Table~\ref{tab:main_results}.

\paragraph{Joint proposals.}
Joint proposals reduce denoising time by 8.39\% (S to F) with a 0.0003 gain in $q_6$. S can combine mechanisms across proposals; F edits them together. Under a common 32-edit cap, F uses 28 edits and achieves 2.48\% lower common-panel denoising latency than S.

\paragraph{Execution feedback.}
With the same evaluation and parent selection, measured proposer feedback (F vs.\ N) reduces denoising time by 12.66\% and raises $q_6$ by 0.0012. Among 96 candidates per arm, the fraction that meets the quality criteria and improves parent latency rises from 12.50\% to 43.75\%.

\paragraph{Searcher adaptation.}
Adaptive guidance (search arm A vs.\ F) reduces denoising time by 6.56\% and E2E time by 5.87\% with $\Delta q_6=-0.0002$, including 8 of 32 candidates spent on guidance comparison. Under a common 28-GPU-hour cap, adaptive guidance yields 5.64\% lower common-panel denoising latency.

\begin{figure*}[!t]
    \centering
    \includegraphics[width=0.78\textwidth]{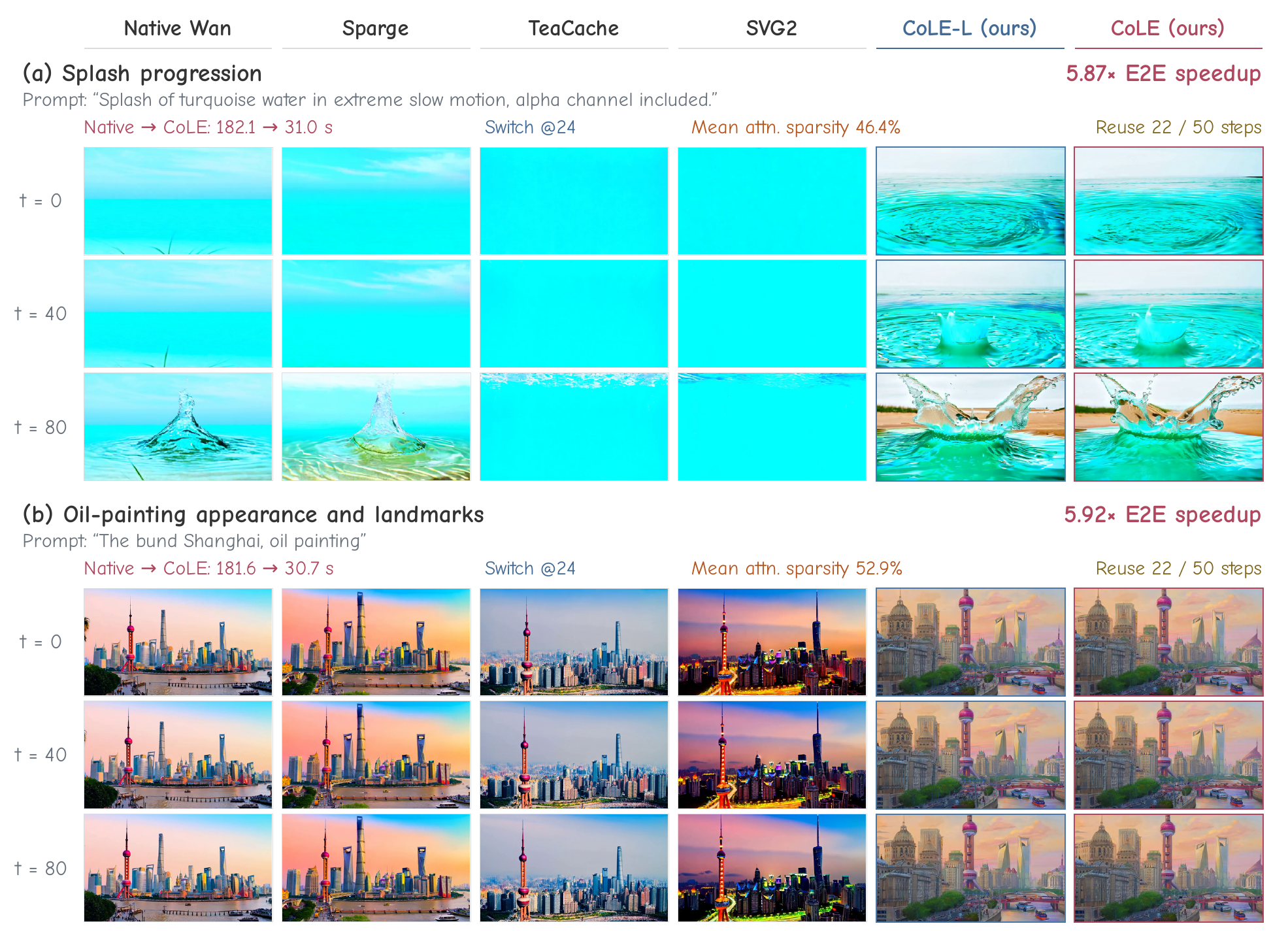}
    \caption{\textbf{Visual quality under accelerated generation.} Matched prompts and seeds at frames $t=0,40,80$. CoLE-L and CoLE retain (a) splash progression and (b) the requested oil-painting appearance and recognizable landmark arrangement. Annotations report CoLE's speedup, switch, attention sparsity, and reused steps.}
    \label{fig:qualitative_comparison}
    \vspace{-3mm}
\end{figure*}

\begin{table}[!t]
    \centering
    \footnotesize
    \setlength{\tabcolsep}{3pt}
    \caption{\textbf{Additional backbones with the reused controller}. CogVideoX-2B: $720\times480$, 49 frames, 8 FPS; Wan2.2-TI2V-5B: $704\times1280$, 121 frames, 24 FPS, CFG $=5.0$, \texttt{model\_cpu\_offload}.}
    \label{tab:auxiliary_results}
    \vspace{-1.5mm}
    \begin{tabular}{lrrrrr}
        \toprule
        \textbf{Method} & \tablehead{c}{Total$\,\uparrow$} & \tablehead{c}{Qual.$\,\uparrow$} & \tablehead{c}{Sem.$\,\uparrow$} & \tablehead{c}{E2E (s)$\,\downarrow$} & \tablehead{c}{Speedup$\,\uparrow$} \\
        \midrule
        \multicolumn{6}{@{}l}{\textbf{CogVideoX-2B}} \\
        Native & \textbf{78.812} & 81.121 & \textbf{69.575} & 69.297 & 1.000$\times$ \\
        Sparge~\cite{zhang2025sparge} & 77.960 & 80.650 & 67.204 & 61.010 & 1.136$\times$ \\
        \rowcolor{gray!10}
        CoLE & 78.536 & \textbf{81.158} & 68.047 & \textbf{27.037} & \textbf{2.563$\times$} \\
        \midrule
        \multicolumn{6}{@{}l}{\textbf{Wan2.2-TI2V-5B}} \\
        Native & \textbf{83.886} & \textbf{85.539} & \textbf{77.276} & 415.729 & 1.000$\times$ \\
        Sparge~\cite{zhang2025sparge} & 82.170 & 83.892 & 75.281 & 265.913 & 1.563$\times$ \\
        \rowcolor{gray!10}
        CoLE & 83.134 & 84.784 & 76.531 & \textbf{126.901} & \textbf{3.276$\times$} \\
        \bottomrule
    \end{tabular}
    \vspace{-2.5mm}
\end{table}

\subsection{Additional backbones, visual quality, and cost}
\label{sec:exp_backbones}
\label{sec:exp_qualitative_cost}

\paragraph{Additional backbones.}
Reusing the frozen controller with updated programs, CoLE achieves \textbf{2.563$\times$} and \textbf{3.276$\times$} E2E speedups on CogVideoX-2B~\cite{yang2024cogvideox} and Wan2.2-TI2V-5B, within 0.276 and 0.752 Total points of Native (Table~\ref{tab:auxiliary_results} and Appendix~\ref{sec:auxiliary_transfer}).

\paragraph{Motion and style preservation.}
In Figure~\ref{fig:qualitative_comparison}, CoLE-L and CoLE capture the splash crown and its expansion (weak in TeaCache and SVG2) and retain the requested oil-painting appearance and recognizable landmark arrangement.

\paragraph{Computation and cost.}
CoLE uses an estimated 5.917 DiT PFLOPs/video, versus 28.300 for Native Wan and 8.893 for CoLE-L (Table~\ref{tab:main_results}). The base controller averages \textbf{164 ms/video} (\textbf{0.28\%} of denoising) across 1,892 resolution--sparsity trajectories. The four-arm ablation campaign costs 411.48 GPU-hours and 462 LLM responses (Table~\ref{tab:search_ablation}); deployment uses no LLM.

\section{Conclusion}

CoLE coordinates resolution scheduling, sparse attention, and prediction reuse without changing pretrained video diffusion weights. Its state-conditioned controller supplies action preferences, while conditional programs refine their joint execution through offline evolution. Complete-trajectory evaluation recomputes downstream decisions to capture how edits alter subsequent computation and the quality--latency tradeoff. Controlled studies support sample conditioning, joint proposals, execution feedback, and adaptive search guidance. CoLE achieves $5.91\times$ and $6.59\times$ E2E speedups over Native Wan on VBench and EvalCrafter with near-matched or improved aggregate quality. Reusing the frozen controller with updated programs yields $2.56\times$ and $3.28\times$ speedups on CogVideoX-2B and Wan2.2-TI2V-5B. Deployment executes only the controller and selected program, retaining state-dependent coordination without LLM inference.

{\small
\setlength{\bibsep}{0pt}
\bibliography{references}
}

% \FloatBarrier
% \clearpage
\appendix
\setcounter{table}{0}
\setcounter{figure}{0}
\setcounter{equation}{0}
\renewcommand{\thetable}{S\arabic{table}}
\renewcommand{\thefigure}{S\arabic{figure}}
\renewcommand{\theequation}{S\arabic{equation}}
\renewcommand{\theHtable}{appendix.\arabic{table}}
\renewcommand{\theHfigure}{appendix.\arabic{figure}}
\renewcommand{\theHequation}{appendix.\arabic{equation}}
\renewcommand{\arraystretch}{1.05}

\pdfbookmark[0]{Appendices}{cole-appendices}
\section*{Appendices}

Figure~\ref{fig:overview} shows three action readouts in its learning panel:
resolution, sparsity, and prediction reuse. CoLE-L uses all three learned
readouts. At deployment, CoLE coordinates the same three decisions with the
frozen resolution--sparsity controller and a program that selects the reuse
template and can override the resolution and sparse actions.
Sections~\ref{sec:architecture}--\ref{sec:supp_strategy} describe learning,
execution, and evolution. Sections~\ref{sec:protocol}--\ref{sec:supp_search_ablation}
give the evaluation settings and results.

\section{Evaluated variants and metric conventions}
\label{sec:scope}

CoLE-L is the complete learned controller with resolution, sparse-attention,
and prediction-reuse readouts. CoLE-L w/o cache is its learned
resolution--sparsity base with prediction reuse disabled. CoLE freezes this
base and uses a conditional program to coordinate the three execution
decisions. We use $P_0$ for the frozen base with the default \code{balanced}
reuse template, and $P^\star$ for the deployed program selected by the
offline evolution procedure.

The six-dimensional normalized score $q_6$ is used for controller supervision,
program search, and mechanism diagnostics. Controller supervision uses the
full-metric evaluator defined below. Program search and controlled search use
the lightweight evaluator with clipped normalization and the flickering proxy.
The final benchmark tables use the official VBench and EvalCrafter evaluators,
with their reported aggregate metrics. Latency is reported separately as
denoising time and end-to-end time under the timing boundaries in
Section~\ref{sec:protocol}.

The controller is trained on in-house prompt data, and the evolution and
joint-edit studies use in-house prompt panels for their respective
experiments. In particular, the 128-prompt panels used for program
selection and joint-edit diagnostics are internal panels rather than subsets
of the official VBench prompts. The complete 946-prompt VBench suite is used
for the final benchmark evaluation.

\begin{table*}[t]
    \centering
    \small
    \setlength{\tabcolsep}{4pt}
    \caption{Experimental panels and their roles. Prompt identities are
    described by experimental role, with official VBench and EvalCrafter
    reserved for the final benchmark evaluations.}
    \label{tab:protocol_overview}
    \begin{tabularx}{\textwidth}{@{}l l c Y@{}}
        \toprule
        Study & Prompt panel & Seeds & Role \\
        \midrule
        Controller learning & 937 in-house prompts & 5 & Matched counterfactual supervision for CoLE-L. \\
        Program evolution & 4 matched + 2 historical pairs & Per iteration & Local proposal screening and replay. \\
        Program selection & 128 in-house prompts & 1 selection / 5 evaluation & Checkpoint selection followed by paired evaluation of the frozen program. \\
        Joint-edit diagnostic & 128 in-house prompts & 3 & Four-way interaction measurement in Table~\ref{tab:joint_edit_diagnostic}. \\
        Controlled search & 16 candidate / 32 common / 64 report & 1 / 2 / 3 & Search-arm comparison under a shared candidate budget. \\
        VBench & 946 official prompts & 5 & Final benchmark quality and latency. \\
        EvalCrafter & 700 official prompts & Protocol in main paper & Final external benchmark. \\
        New-prompt check & 160 in-house prompts & 3 & Paired evaluation after the deployed program was frozen. \\
        \bottomrule
    \end{tabularx}
\end{table*}

\section{Learning the controller}
\label{sec:architecture}

\subsection{Shared observation encoder and action readouts}

The shared encoder pools latent, attention, text, and progress/noise streams.
Latent and attention tokens receive frame/spatial and layer/head/query
coordinates, respectively. Four learned queries summarize each tensor stream,
and one Transformer layer fuses the pooled tokens with global, text, and
trajectory tokens. The encoder returns five 32-dimensional summaries whose
concatenation gives the 160-dimensional readout state. For each mechanism $h$,
the corresponding readout projects the state and its decision context to
$z^h$ and the candidate descriptor to $d_j^h$. Its logit is
\begin{equation}
    \ell_j^h=H_h\!\left(
      z^h,d_j^h,z^h\odot d_j^h,\lvert z^h-d_j^h\rvert
    \right).
    \label{eq:supp_candidate_scoring}
\end{equation}
The resolution readout scores switch candidates at the shared probe.
The sparse readout scores operating points for the current denoising
window. Together with the shared encoder, they form the 256,608-parameter
resolution--sparsity base.

The third readout scores the six prediction-reuse templates in CoLE-L.
It has 14,915 parameters and uses the shared probe state and the selected
switch. Its nine-dimensional decision context
encodes progress, noise, switch position, and pre/post-switch geometry.
The eight-dimensional cache candidate descriptors include the off indicator,
change threshold and reuse cap features, protected and eligible fractions, and
slots for expected reuse and time reduction.
Tables~\ref{tab:controller_config} and~\ref{tab:parameter_breakdown} specify the
evaluated checkpoint.

\begin{table}[t]
    \centering
    \small
    \caption{Encoder and action-readout configuration of the evaluated
    CoLE-L controller.}
    \label{tab:controller_config}
    \begin{tabularx}{\columnwidth}{Yl}
        \toprule
        Field & Value \\
        \midrule
        Latent channels / patch $(F,H,W)$ & 16 / $(1,4,13)$ \\
        Attention channels / keys & 1 / 512 \\
        Text embedding / context width & 4096 / 2 \\
        Shared / adapter width & 32 / 32 \\
        Latent / attention learned queries & 4 / 4 \\
        Cross-attention / fusion depth & 1 / 1 \\
        Attention heads / dropout & 4 / 0.1 \\
        Sampled layers & $0,5,10,15,20,25$ \\
        Sampled heads / queries / keys & 2 / 64 / 512 \\
        Switch / sparse descriptor width & 6 / 4 \\
        Sparse decision-feature width & 5 \\
        Cache candidate / decision width & 8 / 9 \\
        \bottomrule
    \end{tabularx}
\end{table}

\begin{table}[t]
    \centering
    \small
    \caption{Trainable parameters in the complete CoLE-L controller and its
    w/o-cache ablation.}
    \label{tab:parameter_breakdown}
    \begin{tabular}{lr}
        \toprule
        Module & Parameters \\
        \midrule
        Shared observation encoder & 227,328 \\
        Trajectory-head resolution readout & 13,421 \\
        Sparse embedding, adapter, and head & 15,859 \\
        Trajectory-head velocity-cache readout & 14,915 \\
        \midrule
        \rowcolor{gray!10}
        CoLE-L w/o cache total & 256,608 \\
        \rowcolor{gray!10}
        CoLE-L total & 271,523 \\
        \bottomrule
    \end{tabular}
\end{table}

\subsection{Matched trajectory targets}
\label{sec:training}

For supervision, each action is compared with a reference on the same
prompt and initial noise. Let $\mathcal D$ be the six video quality
dimensions in Table~\ref{tab:quality_normalization}. For raw dimension score
$m_d(a)$ of the completed video under plan $a$, define
\begin{equation}
    n_d(a)=\frac{m_d(a)-l_d}{u_d-l_d},
    \qquad
    q(a)=\frac{1}{6}\sum_{d\in\mathcal D}\widetilde m_d(a).
    \label{eq:supp_quality_definition}
\end{equation}
Each raw per-video score uses its dimension-specific bounds in
Table~\ref{tab:quality_normalization}, including $(0,100)$ for imaging
quality. The full-metric evaluator uses $\widetilde m_d=n_d$. The lightweight
evaluator clips $n_d$ to $[0,1]$ and uses a frame-difference proxy for
temporal flickering on custom inputs. In its per-strategy summary, it uses
the imaging-quality score already normalized by VBench. We denote the
six-metric mean by $q_6$ in the diagnostics.
The official VBench Total, Quality, and Semantic aggregates use the
full-suite protocol in Section~\ref{sec:protocol}.

\begin{table}[t]
    \centering
    \small
    \caption{Fixed normalization bounds for the six VBench metrics used in
    controller supervision. All six dimensions receive equal weight.}
    \label{tab:quality_normalization}
    \begin{tabular}{lrr}
        \toprule
        Metric & $l_d$ & $u_d$ \\
        \midrule
        Subject consistency & 0.1462 & 1.0000 \\
        Background consistency & 0.2615 & 1.0000 \\
        Temporal flickering & 0.6293 & 1.0000 \\
        Motion smoothness & 0.7060 & 0.9975 \\
        Aesthetic quality & 0.0000 & 1.0000 \\
        Imaging quality & 0.0000 & 100.0000 \\
        \bottomrule
    \end{tabular}
\end{table}

For candidate $a$ and matched reference $a_0$, label construction combines a
higher-is-better scalar quality score $q$ with controller-inclusive denoising
time $t_{\mathrm{inf}}$:
\begin{equation}
  \mathcal U(a;a_0)=q(a)-q(a_0)
  +0.09\left(1-\frac{t_{\mathrm{inf}}(a)}{t_{\mathrm{inf}}(a_0)}\right).
  \label{eq:supp_utility}
\end{equation}
The utility weight is $0.09$. Soft-target temperatures are task-specific;
the resolution--sparsity settings are given below, and cache supervision uses
$\eta_v=0.10$ in Equation~\ref{eq:supp_cache_targets}.

For each prompt--seed pair, resolution supervision compares switch steps
18, 21, and 24 under a common reference sparse setting. Sparse supervision
fixes the switch and shares one all-\code{keep} reference across the four
windows. Each window contributes three variant trajectories, one each for
\code{safer1}, \code{aggr1}, and \code{aggr2}, with the other windows set
to \code{keep}.

\begin{table*}[t]
    \centering
    \small
    \setlength{\tabcolsep}{5pt}
    \caption{First-stage optimization of the resolution readout and sparse head.
    The two learning rates in phase 4 apply to the trainable encoder modules and the task branches.}
    \label{tab:training_phases}
    \begin{tabularx}{\textwidth}{clYYlll}
        \toprule
        Phase & Epochs & Trainable modules & Loss & LR & Selected & Continuation \\
        \midrule
        1 & 20 & Resolution--sparsity controller & Soft CE for switch and sparse
        tasks & $10^{-4}$ & Epoch 20 & Epoch 20 \\
        2 & 10 & Both adapters/heads; shared encoder frozen & Hard CE for both
        tasks & $3\times10^{-4}$ & Epoch 7 & Epoch 10 \\
        3 & 15 & Sparse embedding, adapter, and head & Sparse hard CE &
        $10^{-4}$ & Epoch 14 & Epoch 15 \\
        \rowcolor{gray!10}
        4 & 10 & Fusion Transformer/output norm plus both task branches & Hard CE
        for both tasks & $10^{-5}/10^{-4}$ & Epoch 5 & Cache-stage initialization \\
        \bottomrule
    \end{tabularx}
\end{table*}

\subsection{Optimizing the resolution--sparsity base}

Each of the 937 in-house training prompts is paired with each of five rollout seeds
(20260402--20260406). Before aggregation across seeds, the 4,685 pairs give
4,685 resolution comparisons and 14,055 complete switch trajectories.
Each pair supplies four candidate windows for sparse supervision.
Both training streams use batch size 3. The shorter stream cycles so the
two tasks contribute equally.

The first phase uses utility-derived soft targets to preserve near ties.
Subsequent phases use hard targets, with the trainable modules and learning
rates given in Table~\ref{tab:training_phases}. Each phase starts from the
last checkpoint of the previous phase. The selected checkpoint from phase~4
supplies the frozen base for CoLE and the cache-stage initialization for
CoLE-L. Table~\ref{tab:training_metrics} reports training-set diagnostics
for the checkpoints selected by regret.

All phases use AdamW, weight decay 0.01, gradient-norm clipping at 1.0,
bfloat16 automatic mixed precision, no class reweighting, and no label
smoothing. Switch and sparse task weights are 1.0. Phase 1 uses
switch soft-target temperature 0.75 and sparse soft-target temperature 0.002.
Phase 4 updates 12,768 fusion/output-normalization parameters at $10^{-5}$ and
29,280 branch parameters at $10^{-4}$; tensor/text projections and both
cross-attention pooling blocks remain frozen.

\begin{table}[t]
    \centering
    \scriptsize
    \setlength{\tabcolsep}{3pt}
    \caption{Training diagnostics at each selected phase checkpoint. Accuracy is in percent and regret is computed under the phase selection objective.}
    \label{tab:training_metrics}
    \begin{tabular}{crrrr}
        \toprule
        Phase & Epoch & Switch acc. & Sparse acc. & Switch / sparse regret \\
        \midrule
        1 & 20 & 88.05 & 78.19 & 0.000218 / 0.000805 \\
        2 & 7 & 92.42 & 80.36 & 0.000091 / 0.000724 \\
        3 & 14 & -- & 83.80 & -- / 0.000607 \\
        \rowcolor{gray!10}
        4 & 5 & 94.13 & 84.31 & 0.000081 / 0.000598 \\
        \bottomrule
    \end{tabular}
\end{table}

\subsection{Training the CoLE-L cache readout}

Cache supervision uses contexts $m=(\tau,\mathbf s,o^{\mathrm{traj}})$
from cache-disabled rollouts of the selected resolution--sparsity
checkpoint. For each context, the six cache candidates run complete
trajectories from the same initial noise, with the switch, sparse actions,
and window schedule held fixed. Each run is compared with the \code{off}
reference. The same utility in
Equation~\ref{eq:supp_utility} yields
\begin{equation}
    \begin{aligned}
        u_{m,j}^{v}
        &=\mathcal U\bigl((m,\kappa_j);(m,\kappa_{\mathrm{off}})\bigr),\\
        y_{m,j}^{v}
        &=\frac{\exp(u_{m,j}^{v}/\eta_v)}
        {\sum_{j'}\exp(u_{m,j'}^{v}/\eta_v)}.
    \end{aligned}
    \label{eq:supp_cache_targets}
\end{equation}
The reuse sampling budget covers 586 of the in-house prompts across the five seeds, giving
2,930 six-template contexts. We split by prompt, keeping all seeds and
templates together. The 469 training prompts yield 2,345 contexts and the
117 validation prompts yield 585. During online execution, later windows
receive observations from the trajectory produced by the active policy.

All training contexts have unit weight. The cache readout minimizes the
mean soft cross-entropy over training contexts $\mathcal M$,
\begin{equation}
    \mathcal L_v=-\frac{1}{|\mathcal M|}\sum_{m\in\mathcal M}
    \sum_j y_{m,j}^{v}\log\pi_v(\kappa_j\mid o_m^{\mathrm{traj}},\tau_m).
\end{equation}
AdamW updates the 14,915 cache-readout parameters with learning rate
$3\times10^{-4}$ and weight decay 0.01. The encoder and base readouts
stay frozen. Training runs for eight epochs with batch size two, retaining
the final singleton in each epoch.
At each epoch, training regret averages the gap between the highest template
utility and the utility of the predicted template over the 2,345 training
contexts. We select the earliest epoch attaining the lowest mean training
regret and use the validation split for monitoring.

\paragraph{Cost of generating supervision.}
The full supervision budget covers 14,055 resolution trajectories,
60,905 sparsity trajectories, and 17,580 reuse trajectories when each stage
collects its own data. Comparable end-to-end timings put the 92,540
trajectory budget at approximately 1,740 GPU-hours. Shared resolution prefixes
and within-stage references are counted once, with the \code{safe} runtime
estimated midway between \code{off} and \code{balanced}.

\section{Executing a coordinated policy}
\label{sec:runtime_contract}

\begin{table}[t]
    \centering
    \small
    \caption{Causal scalar families available to strategy rules.}
    \label{tab:strategy_features}
    \begin{tabularx}{\columnwidth}{lY}
        \toprule
        Family & Available information \\
        \midrule
        Phase & Progress and current resolution regime \\
        History & Previous sparse action and elapsed steps since changes \\
        Structure & Energy concentration and coarse-gradient statistics \\
        Motion & Latent temporal-difference statistics \\
        Attention & Previous support-ratio and top-probability statistics \\
        Efficiency & Realized sparse execution density \\
        Context & Decision step; sparse window or selected switch when causally available \\
        \bottomrule
    \end{tabularx}
\end{table}

\begin{table*}[t]
    \centering
    \small
    \caption{Decision schedule on Wan2.1. Captures come from the preceding denoising
    step. Each sparse action remains active for its window.}
    \label{tab:runtime_cadence}
    \begin{tabularx}{\textwidth}{@{}lclY@{}}
        \toprule
        Decision & Step & Capture & State and effect \\
        \midrule
        Prefix sparsity & 3 & Step 2 & Selects the low-resolution sparse action.
        The eventual switch sets the endpoint of this window. \\
        Resolution, then reuse & 14 & Step 13 & Resolves the switch from the
        shared probe state, then selects a reuse template using the effective switch. \\
        Transition sparsity & $\tau$ & Step $\tau-1$ & Selects the transition
        action at the switch using the preceding observation. \\
        Body sparsity & $b(\tau)$ & Step $b(\tau)-1$ & Selects the body action
        after the transition using its own preceding observation. \\
        Late sparsity & 40 & Step 39 & Selects the action for steps 40--49. \\
        \bottomrule
    \end{tabularx}
\end{table*}

\subsection{Action sources and rule priority}

CoLE's deployed program can set the resolution switch, the sparse action
for each window, and the prediction-reuse template. Each rule specifies
its mechanism, a window for sparse rules, a conjunction of scalar
comparisons, and an action. The first matching rule supplies the effective
action. The defaults are the frozen readouts' choices for resolution and
sparsity and the \code{balanced} template for reuse. In the CoLE-L w/o
cache ablation, the controller selects resolution and sparsity with
prediction reuse disabled.

Programs contain up to 24 rules with up to four comparisons per rule. An
empty predicate applies throughout the rule's scope. The available
state is indexed by decision point (Table~\ref{tab:strategy_features}).
Missing or nonfinite values fail the comparison. Once chosen, the effective
switch becomes an input to reuse selection and to the later sparse
decisions. A sparse \code{keep} rule applies the reference operating point
in Table~\ref{tab:sparse_actions}.

\subsection{Decision cadence and switch-relative windows}

The runtime acts on the state available at each denoising boundary.
Table~\ref{tab:runtime_cadence} gives the zero-based schedule on the primary
Wan2.1 backbone. The prefix sparse action is chosen before the switch
decision. At step~14, the runtime resolves the effective switch $\tau$ before
choosing the reuse template $\kappa$. CoLE-L queries the resolution
readout and then the reuse readout. In CoLE, rule evaluation follows
the same order and may use prefix statistics measured during the current
rollout. The effective switch sets window boundaries and protected steps.

For a 50-step schedule the first three steps use dense attention. The four
half-open sparse windows partition steps 3--49:
\begin{align}
    \mathcal W_{\mathrm{pre}}(\tau)&=[3,\tau),&
    \mathcal W_{\mathrm{trans}}(\tau)&=[\tau,b(\tau)),\\
    \mathcal W_{\mathrm{post}}(\tau)&=[b(\tau),40),&
    \mathcal W_{\mathrm{late}}&=[40,50).
\end{align}
Here $b(\tau)=\min(\max(\tau+5,26),40)$.
Table~\ref{tab:window_boundaries} gives the exact intervals and
Table~\ref{tab:sparse_actions} gives the SpargeAttention operating points
used by the Wan2.1 controller. Each action applies to the supported attention
heads throughout its window. In strict sparse mode a kernel error terminates
the run.

\begin{table}[t]
    \centering
    \small
    \caption{Exact windows for the three evaluated switch candidates.}
    \label{tab:window_boundaries}
    \setlength{\tabcolsep}{4pt}
    \begin{tabular}{ccccc}
        \toprule
        $\tau$ & Prefix & Transition & Post-switch & Late \\
        \midrule
        18 & $[3,18)$ & $[18,26)$ & $[26,40)$ & $[40,50)$ \\
        21 & $[3,21)$ & $[21,26)$ & $[26,40)$ & $[40,50)$ \\
        24 & $[3,24)$ & $[24,29)$ & $[29,40)$ & $[40,50)$ \\
        \bottomrule
    \end{tabular}
\end{table}

\begin{table}[t]
    \centering
    \small
    \caption{SpargeAttention settings in the evaluated Wan2.1 controller.}
    \label{tab:sparse_actions}
    \begin{tabular}{lc}
        \toprule
        Action & Execution top-$k$ \\
        \midrule
        \code{safer1} & 0.70 \\
        \code{keep} & 0.60 \\
        \code{aggr1} & 0.50 \\
        \code{aggr2} & 0.40 \\
        \bottomrule
    \end{tabular}
\end{table}

\subsection{Prediction-reuse templates and refreshes}

\begin{table}[t]
    \centering
    \small
    \caption{Velocity-cache action semantics shared by CoLE-L and CoLE.}
    \label{tab:velocity_cache_actions}
    \begin{tabular}{lcc}
        \toprule
        Action & Change threshold & Max. consecutive reuse \\
        \midrule
        \code{off} & 0.00 & 0 \\
        \code{safe} & 0.06 & 2 \\
        \code{balanced} & 0.10 & 3 \\
        \code{fast} & 0.15 & 4 \\
        \code{turbo} & 0.20 & 5 \\
        \code{ultra} & 0.30 & 7 \\
        \bottomrule
    \end{tabular}
\end{table}

The selected template sets the latent-change threshold and the cap on
consecutive reuse. CoLE and CoLE-L share the six templates in
Table~\ref{tab:velocity_cache_actions}. At an eligible step $t$, the cache
checks the relative change between the current latent input $x_t$ and the
input $x_{t'}$ of the last refresh:
\begin{equation}
    \delta_t=\frac{\lVert x_t-x_{t'}\rVert_2}{d(x_{t'})},
    \qquad
    d(x)=
    \begin{cases}
        \lVert x\rVert_2 & \lVert x\rVert_2>10^{-12},\\
        1 & \text{otherwise}.
    \end{cases}
\end{equation}
Reuse requires an initialized cache with compatible shape, a change at or
below the chosen threshold, and a reuse count below the template cap.
It supplies the most recent guided prediction to the sampler, which still
advances the latent by one step. A fresh computation resets the reuse
count and updates the stored prediction and its latent reference.

Protected steps execute fresh computation. They cover the early prefix
through cache selection, observation sources, sparse-window starts, the
resolution switch and its one-step guards, and the final step. Shape changes
reset the cache. These constraints ensure that rule and controller decisions
receive fresh observations at their prescribed capture points.

\FloatBarrier
\section{Evolving programs from execution feedback}
\label{sec:supp_strategy}

\subsection{A joint edit on a recorded trajectory}

The iteration shown in Figures~\ref{fig:cole_execution}--\ref{fig:cole_evolution} retains the parent's three
rules, including \code{ultra} reuse, and adds a density-conditioned switch rule
and a body-attention rule using \code{aggr1} (top-$k=0.50$).

Table~\ref{tab:recorded_program} follows both programs on the same
prompt and seed. At step~14, both runs measured prefix density 0.50 and the
controller proposed switch step~21. The candidate delayed the switch to
step~24, moving the body start from step~26 to step~29. The later switch also
changed the controller's transition recommendation, while the added body rule
raised top-$k$ from 0.40 to 0.50 at the new body boundary.

The search screened the edit on four inputs and replayed it on two
historical inputs. Across the six pairs, the candidate met the quality
criteria relative to the fixed \code{balanced} reference and reduced mean
denoising time by 0.28 seconds relative to its parent
($\Delta q_6=+0.00057$). It became the parent for the next proposal.

\begin{table*}[t]
    \centering
    \small
    \caption{Joint proposal from Figures~\ref{fig:cole_execution}--\ref{fig:cole_evolution}, executed on
    in-house prompt 0224 with seed 20260403. Rules 1--3 are inherited and rules 4--5 are
    added, numbered in program order. Each trace gives the zero-based decision
    step and the default $\to$ executed action.}
    \label{tab:recorded_program}
    \setlength{\tabcolsep}{4pt}
    \begin{tabularx}{\textwidth}{@{}lYclcl@{}}
        \toprule
        & & \multicolumn{2}{c}{Parent trace} & \multicolumn{2}{c}{Candidate trace} \\
        \cmidrule(lr){3-4}\cmidrule(lr){5-6}
        Decision & Candidate rule & Step & Default $\to$ executed & Step & Default $\to$ executed \\
        \midrule
        Prefix sparsity & -- & 3 & \code{aggr1} $\to$ \code{aggr1} & 3 & \code{aggr1} $\to$ \code{aggr1} \\
        Switch step & 4. Prefix attention density $\geq 0.45$: step 24 & 14 & $21\to21$ & 14 & $21\to24$ \\
        Reuse template & 1. Always use \code{ultra} & 14 & \code{balanced} $\to$ \code{ultra} & 14 & \code{balanced} $\to$ \code{ultra} \\
        Transition sparsity & 3. Always use \code{aggr2} & 21 & \code{aggr2} $\to$ \code{aggr2} & 24 & \code{aggr1} $\to$ \code{aggr2} \\
        Body sparsity & 5. Always use \code{aggr1} & 26 & \code{aggr2} $\to$ \code{aggr2} & 29 & \code{aggr2} $\to$ \code{aggr1} \\
        Late sparsity & 2. Coarse latent gradient $\leq 0.07$: use \code{aggr2} & 40 & \code{aggr2} $\to$ \code{aggr2} & 40 & \code{aggr2} $\to$ \code{aggr2} \\
        \bottomrule
    \end{tabularx}
\end{table*}

\subsection{Proposing, evaluating, and retaining programs}

We edit the parent $P_n$ and measure quality against a fixed reference
$P_{\mathrm{ref}}$, the frozen base with \code{balanced} reuse. On panel
$\mathcal D$, the mean paired difference is
\begin{equation}
    \overline{\Delta q}(P)=
    \frac{1}{|\mathcal D|}
    \sum_{i\in\mathcal D}\!
      \left[q(v_i^P)-q(v_i^{P_{\mathrm{ref}}})\right],
    \label{eq:supp_strategy_pairing}
\end{equation}
where $q$ denotes $q_6$ or an individual dimension.
$\mathrm{Eligible}(P,\mathcal D)$ requires $\overline{\Delta q}\geq-0.004$
for $q_6$ and $\geq-0.015$ for aesthetic quality, imaging quality, and
overall consistency individually. Each run must have zero cache-fallback
steps and rule overhead below 0.5\% of denoising time.
$\mathrm{Advance}(C,P_n,\mathcal D)$ holds if $C$ is eligible and either
beats $P_n$ in mean denoising time or restores eligibility on $\mathcal D$.

\par\smallskip
\noindent\begin{minipage}{\columnwidth}
\small
\begin{tabular}{@{}r@{\hspace{0.5em}}>{\raggedright\arraybackslash}p{\dimexpr\linewidth-1.1em\relax}@{}}
\toprule
\multicolumn{2}{@{}l}{\textbf{Algorithm S1. One offline search iteration}}\\
\midrule
1 & Set $P_{n+1}\gets P_n$. Measure $P_n$ and $P_{\mathrm{ref}}$ on four
    matched prompt--seed pairs $D$.\\
2 & Propose $C$ from $P_n$, execution feedback, and search guidance.
    Validate its edits.\\
3 & \textbf{If valid}, execute $C$ from the same noise on $D$. Rebuild its
    windows and recompute downstream decisions. Archive rules, traces, and outcomes.\\
4 & \textbf{If} $C$ passes $\mathrm{Advance}(C,P_n,D)$, replay on the two
    historical pairs $H$. Measure $C$, $P_n$, and $P_{\mathrm{ref}}$ on $H$.
    Set $P_{n+1}\gets C$ if $\mathrm{Eligible}(C,H)$ and
    $\mathrm{Advance}(C,P_n,D\cup H)$.\\
5 & \textbf{At each checkpoint}, evaluate shortlisted programs and fixed
    controls on the common in-house 128-input panel. Retain the fastest eligible
    evolved program on this panel as $P^\star$.\\
\bottomrule
\end{tabular}
\end{minipage}
\par\smallskip

Steps~1--4 describe the local proposal loop, while the common in-house
128-input panel in Step~5 provides checkpoint-level program selection
throughout the production evolution. The trace in
Table~\ref{tab:recorded_program} is one recorded proposal within this process.

The \code{gpt-6.1-sol} proposer receives action catalogs, paired outcomes,
executed traces, state summaries, and recent trials. It returns one validated
edit and hypothesis with one format repair. Validation enforces causal feature
availability and the edit limits of one single-mechanism edit or up to three
edits across two or three mechanisms. Identical program--input pairs reuse
their measurements, and deployment runs $P^\star$ with the frozen controller.

\paragraph{Program selection.}
We selected the deployed program on an in-house 128-prompt panel using seed
20260403. With the frozen controller, \code{ultra} was the fastest
fixed reuse template meeting the quality and runtime criteria. The
five-rule program in Table~\ref{tab:recorded_program} used the same
template and met the same criteria, reducing mean denoising time from
28.55 to 27.95\,s per video. Its switch rule matched 42 inputs and delayed
the switch to step~24 on 37 of them. The controller already selected
step~24 on the other five. Table~\ref{tab:joint_edit_diagnostic} tests the interaction between
switch timing and body sparsity from an earlier search parent.

The seed above identifies the checkpoint-selection run. The five-seed
selection-panel row in Table~\ref{tab:fixed_ultra} evaluates the frozen
program after selection.

\paragraph{Performance on the benchmark and new prompts.}
We paired the deployed program with the fixed \code{ultra} control using
the same frozen controller and initial noise for each prompt and seed.
Over the five shared seeds of Table~\ref{tab:main_results}, the program saved
0.50\,s per video on the complete 946-prompt VBench suite.
On 160 new prompts collected after the program was frozen, it saved
0.39\,s per video across three seeds. Both configurations met all four
quality thresholds on each of these panels (Table~\ref{tab:fixed_ultra}).

\begin{table}[t]
    \centering
    \small
    \setlength{\tabcolsep}{2pt}
    \captionsetup{skip=4pt}
    \caption{The deployed program ($P^\star$) and fixed \code{ultra}.
    (a) Denoising differences are $P^\star$ minus fixed \code{ultra},
    averaged over seeds within each prompt. The 95\% intervals resample
    paired prompts. The last column counts prompts faster with $P^\star$.
    (b) Mean quality differences on the new in-house prompts use fixed
    \code{balanced} as the reference.}
    \label{tab:fixed_ultra}
    \textbf{(a) Paired denoising time}\par
    \begin{tabular*}{\columnwidth}{@{\extracolsep{\fill}}lrrrr@{}}
        \toprule
        Prompts & Seeds & $\Delta$ (s) & 95\% CI (s) & Faster \\
        \midrule
        In-house selection (128) & 5 & $-0.58$ & $[-0.72,-0.43]$ & 94/128 \\
        Full VBench (946) & 5 & $-0.50$ & $[-0.56,-0.45]$ & 658/946 \\
        New in-house (160) & 3 & $-0.39$ & $[-0.54,-0.25]$ & 103/160 \\
        \bottomrule
    \end{tabular*}
    \par\smallskip
    \textbf{(b) Quality differences from balanced on new in-house prompts}\par
    \begin{tabular*}{\columnwidth}{@{\extracolsep{\fill}}llrrrr@{}}
        \toprule
        Prompts & Policy & $q_6$ & Aesthetic & Imaging & Overall \\
        \midrule
        160 & \code{ultra} & $-0.00109$ & $-0.00234$ & $-0.00638$ & $-0.00358$ \\
        160 & $P^\star$   & $-0.00162$ & $-0.00207$ & $-0.00686$ & $-0.00544$ \\
        \bottomrule
    \end{tabular*}
\end{table}

\subsection{Updating proposal guidance}

Every 20 iterations, the agent uses feedback to revise its proposal guidance,
operator preferences, and up to eight trial-linked lessons. Each searcher gets
two proposals per task, with identical starting evidence, two proposal inputs,
and two separate grading inputs. A revision must pass quality and runtime checks
on both tasks and either reduce aggregate latency or restore eligibility
(controlled search in Section~\ref{sec:supp_search_ablation}).

At iteration~240, the revised guidance restored eligibility on the second task
by bringing imaging quality from 0.0256 below the reference to within the
0.015 tolerance, at an 11.31\,s denoising cost. On the first task, both
versions qualified and the revision saved 4.25\,s. It favored window-specific
sparsity and joint switch--sparsity edits. Table~\ref{tab:search_ablation} compares adaptive
and fixed guidance across three searches per arm.

The deployed-program search used approximately 70 GPU-hours for video
generation and quality scoring, summed over active jobs on four RTX~5090 GPUs.

\FloatBarrier

\section{Benchmark protocol and extended results}
\label{sec:protocol}

\subsection{Generation and comparison settings}

Table~\ref{tab:wan_config} gives the primary Wan2.1 setup. Sparge uses
top-$k=0.5$ \cite{zhang2025sparge}. TeaCache uses a residual threshold of 0.08
\cite{liu2025teacache}. SVG2 uses 20\% dense warmup, Q/K centroid counts of
300/1000, and top-$p=0.9$ \cite{yang2025svg2}.

\paragraph{Allocation controls in Table~\ref{tab:coordination_ablation}.}
The fixed recipe is selected by averaging the sum of the archived switch
utility and four single-window utility changes over 141 validation prompts.
The ranking enumerates $3\times4^4=768$ choices and selects switch~21,
\code{safer1} in the prefix, and \code{aggr2} in each subsequent window.
The independent control trains the resolution and sparse policies separately
and rebuilds sparse windows from the selected switch during execution.
The fixed reuse control runs the same learned base with the \code{balanced}
template throughout reuse-eligible steps. The sample-state and phase
ablations retrain the affected controller configurations.

\paragraph{Benchmark aggregation.}
VBench uses the official evaluator on 946 prompts and 16 dimensions
\cite{huang2023vbench}. The main comparison uses five shared generation
seeds. EvalCrafter uses its official 700-prompt evaluation
\cite{liu2023evalcrafter}, with Total rounded after summing unrounded visual,
text--video, motion, and temporal components. Matched-panel diagnostics use
$q_6$ under the conventions in Table~\ref{tab:protocol_overview}.

\subsection{Latency and analytical DiT computation}
\label{sec:dit_compute}

After loading, compilation, and warmup, end-to-end timing covers text
encoding, latent preparation, denoising, VAE decoding, and postprocessing.
Timing stops before MP4 writing. Denoising includes controller calls, rule
evaluation, resolution transitions, sparse attention, and cache operations.
The base controller averages 164\,ms per video (0.28\% of denoising) over
1,892 resolution--sparsity trajectories.

\begin{table*}[t]
    \centering
    \small
    \caption{Primary Wan2.1 generation and execution settings.}
    \label{tab:wan_config}
    \begin{tabularx}{\textwidth}{lY}
        \toprule
        Field & Setting \\
        \midrule
        Backbone & Wan2.1-T2V-1.3B \cite{wan2025wan} \\
        Output geometry & $480\times832$, 81 frames, 16 FPS \\
        Denoising / guidance / dtype & 50 / 5.0 / bfloat16 \\
        Initial resolution scale & 0.75 \\
        CoLE-family flow shift & 7 before / 9 after switch \\
        Switch candidates / probe & $\{18,21,24\}$ / step 14 \\
        Sparse implementation & SpargeAttention, strict execution \\
        Per-video device & One NVIDIA GeForce RTX 5090 \\
        Driver / OS & NVIDIA 580.105.08 / Ubuntu 22.04.5 LTS \\
        Python & 3.12.13 \\
        CUDA / PyTorch & PyTorch 2.11.0+cu128 (CUDA 12.8 build; cuDNN 9.1.0) \\
        Core libraries & Diffusers 0.33.1; Transformers 4.45.2; Accelerate
        1.12.0 \\
        \bottomrule
    \end{tabularx}
\end{table*}

For one guidance branch with $N$ video tokens, $L$ text tokens, hidden
width $D$, feed-forward width $F$, $B$ Transformer blocks, and attention
density $\rho$, the dominant block multiply--accumulates (MACs) are
\begin{equation}
    B\bigl(6ND^2+2LD^2+2\rho N^2D+2NLD+2NDF\bigr).
\end{equation}
We add patch, time/text-conditioning, and output projections, count two
FLOPs per MAC, and sum both classifier-free guidance branches. Velocity
reuse skips both branches. TeaCache reuses the cached blocks and runs the
outer projections. The count excludes text encoding, decoding, scheduler
and controller work, normalization, activations, softmax, RoPE, sparse
routing, memory traffic, and I/O.

\paragraph{Worked example.}
On VBench prompt 0493 (seed 20260406), CoLE used 3 dense steps, 25 sparse
steps, and 22 reuse steps. The 56 branch calls across the 28 fresh steps
cost $2.89318\times10^{15}$ MACs at their executed geometries and
densities, or 5.786 DiT PFLOPs. Across all 946 prompts at this seed,
the mean is 5.916681 PFLOPs/video, rounded to 5.917 in
Table~\ref{tab:main_results} (Native Wan 28.300, CoLE-L 8.893). VBench quality uses five seeds.

\subsection{Wan2.1 quality by dimension and seed}

On the full VBench suite, CoLE reduces E2E latency from 43.292\,s
(CoLE-L) to 30.604\,s per video (29.31\%). Five-seed Total scores are
82.274 for CoLE-L and 82.254 for CoLE. Quality rises by 0.327 points and
Semantic falls by 1.408 points. CoLE scores higher on Dynamic Degree and
Aesthetic Quality and lower on Spatial Relationship
(Table~\ref{tab:vbench_dimensions}). Table~\ref{tab:vbench_seed_stability}
reports five-seed means and cross-seed variation.

With the reuse template fixed to \code{ultra}, the control scores 82.260
Total, 84.287 Quality, and 74.154 Semantic, compared with 82.254, 84.326,
and 73.966 for CoLE. The full-suite paired difference in
Table~\ref{tab:fixed_ultra} implies 28.02\,s of denoising for fixed
\code{ultra}, using CoLE's 27.52\,s from Section~\ref{sec:exp_overall}.

\begin{table*}[!t]
    \centering
    \small
    \setlength{\tabcolsep}{3pt}
    \caption{Per-dimension scores (0--100) on the complete 946-prompt VBench suite.}
    \label{tab:vbench_dimensions}
    \textbf{Dimensions 1--8}\par\vspace{2pt}
    \begin{tabular}{lrrrrrrrr}
        \toprule
        \textbf{Method} & \shortstack{\textbf{Subject}\\\textbf{cons.}} & \shortstack{\textbf{Background}\\\textbf{cons.}} & \shortstack{\textbf{Aesthetic}\\\textbf{quality}} & \shortstack{\textbf{Imaging}\\\textbf{quality}} & \shortstack{\textbf{Object}\\\textbf{class}} & \shortstack{\textbf{Multiple}\\\textbf{objects}} & \shortstack{\textbf{Color}} & \shortstack{\textbf{Spatial}\\\textbf{relationship}} \\
        \midrule
        Native Wan & 93.377 & 96.599 & 65.060 & 64.550 & 87.516 & 72.180 & 91.175 & 72.596 \\
        Sparge & 93.435 & 96.439 & 65.524 & 64.500 & 86.820 & 67.973 & 87.709 & 68.795 \\
        TeaCache & 92.901 & \textbf{97.477} & \textbf{67.507} & 64.210 & \textbf{88.434} & \textbf{72.210} & \textbf{91.547} & \textbf{73.651} \\
        SVG2 & \textbf{93.802} & 96.222 & 65.560 & \textbf{64.578} & 86.076 & 66.372 & 87.548 & 68.730 \\
        \rowcolor{gray!10}
        CoLE-L w/o cache & 92.790 & 95.845 & 65.408 & 64.184 & 86.962 & 69.848 & 88.782 & 70.805 \\
        \rowcolor{gray!10}
        CoLE-L & 92.831 & 95.883 & 65.289 & 63.752 & 86.946 & 69.146 & 89.684 & 71.763 \\
        \rowcolor{gray!10}
        CoLE & 92.749 & 95.251 & 66.796 & 64.341 & 88.291 & 69.741 & 88.429 & 67.273 \\
        \bottomrule
    \end{tabular}

    \vspace{5pt}
    \textbf{Dimensions 9--16}\par\vspace{2pt}
    \begin{tabular}{lrrrrrrrr}
        \toprule
        \textbf{Method} & \shortstack{\textbf{Scene}} & \shortstack{\textbf{Temporal}\\\textbf{style}} & \shortstack{\textbf{Overall}\\\textbf{cons.}} & \shortstack{\textbf{Human}\\\textbf{action}} & \shortstack{\textbf{Temporal}\\\textbf{flick.}} & \shortstack{\textbf{Motion}\\\textbf{smooth.}} & \shortstack{\textbf{Dynamic}\\\textbf{degree}} & \shortstack{\textbf{Appearance}\\\textbf{style}} \\
        \midrule
        Native Wan & 43.009 & \textbf{23.132} & 25.792 & 94.200 & \textbf{99.463} & 98.048 & 73.056 & 22.482 \\
        Sparge & 41.497 & 22.900 & 25.179 & 91.400 & 99.410 & \textbf{98.243} & 74.167 & 21.704 \\
        TeaCache & 33.480 & 23.027 & 25.861 & \textbf{94.600} & 99.157 & 97.871 & 66.993 & 22.559 \\
        SVG2 & 41.526 & 22.904 & 25.303 & 92.600 & 99.413 & 98.242 & 71.920 & 21.501 \\
        \rowcolor{gray!10}
        CoLE-L w/o cache & 43.285 & 22.976 & 25.928 & 93.600 & 99.157 & 97.563 & 82.500 & \textbf{22.775} \\
        \rowcolor{gray!10}
        CoLE-L & \textbf{43.895} & 22.960 & \textbf{26.044} & 93.200 & 99.170 & 97.635 & 80.833 & 22.744 \\
        \rowcolor{gray!10}
        CoLE & 37.209 & 22.743 & 25.910 & 94.000 & 98.917 & 97.555 & \textbf{84.722} & 22.587 \\
        \bottomrule
    \end{tabular}
\end{table*}

\begin{table}[t]
    \centering
    \small
    \setlength{\tabcolsep}{1pt}
    \caption{Five-seed VBench scores (mean $\pm$ sample SD).
    Standard deviations are sample SDs across the five generation seeds.}
    \label{tab:vbench_seed_stability}
    \begin{tabular}{@{}lccc@{}}
        \toprule
        Method & Total $\uparrow$ & Quality $\uparrow$ & Semantic $\uparrow$ \\
        \midrule
        Native Wan & 82.439 $\pm$ 0.278 & 84.075 $\pm$ 0.270 & 75.897 $\pm$ 0.547 \\
        Sparge & 82.119 $\pm$ 0.464 & 84.282 $\pm$ 0.449 & 73.467 $\pm$ 1.217 \\
        \rowcolor{gray!10}
        CoLE-L & 82.274 $\pm$ 0.510 & 83.999 $\pm$ 0.576 & 75.374 $\pm$ 1.109 \\
        \rowcolor{gray!10}
        CoLE & 82.254 $\pm$ 0.494 & 84.326 $\pm$ 0.537 & 73.966 $\pm$ 0.829 \\
        \bottomrule
    \end{tabular}
\end{table}

\subsection{EvalCrafter components}

Table~\ref{tab:evalcrafter} gives the four EvalCrafter components behind
Table~\ref{tab:main_results}. CoLE has the highest motion and temporal scores in this
comparison. It reaches 228 Total at 27.61 seconds E2E, while CoLE-L reaches
229 Total at 39.26 seconds.

\begin{table*}[!t]
    \centering
    \small
    \setlength{\tabcolsep}{4pt}
    \caption{Full-700 EvalCrafter component scores, rounded Total, and
    end-to-end latency including text encoding and VAE decoding. Total is
    rounded after summing the unrounded component scores.}
    \label{tab:evalcrafter}
    \begin{tabular}{lrrrrrrr}
        \toprule
        Method & Visual $\uparrow$ & T2V $\uparrow$ & Motion $\uparrow$ &
        Temporal $\uparrow$ & Total $\uparrow$ & E2E (s) $\downarrow$ & Speedup $\uparrow$ \\
        \midrule
        Native Wan & \textbf{60.89} & 52.99 & 52.32 & 60.79 & 227 & 181.94 & 1.00$\times$ \\
        Sparge & 60.25 & 53.45 & 52.56 & 60.78 & 227 & 109.14 & 1.67$\times$ \\
        TeaCache & 60.78 & 53.29 & 52.32 & 61.11 & 227 & 95.90 & 1.90$\times$ \\
        SVG2 & 59.91 & 52.22 & 52.79 & 60.41 & 225 & 158.82 & 1.15$\times$ \\
        \midrule
        \rowcolor{gray!10}
        CoLE-L & 60.14 & \textbf{54.64} & 52.99 & 61.64 & \textbf{229} & 39.26 & 4.63$\times$ \\
        \rowcolor{gray!10}
        CoLE & 59.93 & 53.39 & \textbf{53.17} & \textbf{61.86} & 228 & \textbf{27.61} & \textbf{6.59$\times$} \\
        \bottomrule
    \end{tabular}
\end{table*}

\subsection{Transfer to additional backbones}
\label{sec:auxiliary_transfer}

CoLE reuses the resolution--sparsity controller trained on Wan2.1-T2V-1.3B
for CogVideoX-2B~\cite{yang2024cogvideox} and Wan2.2-TI2V-5B. The shared
encoder and its resolution and sparsity readouts remain frozen. A backbone
adapter converts observations and actions to the target pipeline, while a
backbone-specific conditional program is updated offline to override readout
actions and select prediction reuse. The target backbone keeps its own prompt
sequence and scheduler. Controller inputs are observation copies, so the
generation tensors remain in the target model's native format.

\paragraph{Observation and action adapters.}
Each adapter supplies latent patches, sampled attention probabilities, a
mean-pooled 4,096-dimensional positive-prompt embedding over non-padding
positions, and progress/noise context in the source controller format. The
progress coordinate is the zero-based capture index divided by 49. CogVideoX
uses the DDIM noise coefficient $\sqrt{1-\bar\alpha_t}$, while Wan2.2 uses
the scheduler's flow sigma. CogVideoX exposes its 16 native latent channels.
Wan2.2 reduces its 48-channel observation copy to 16 channels
with
\begin{equation}
    \widetilde x_c=\frac{x_c+x_{c+16}+x_{c+32}}{\sqrt{3}},
    \qquad c=0,\ldots,15.
    \label{eq:aux_wan22_channel_map}
\end{equation}
Both adapters edge-pad the spatial axes to multiples of the controller patch
size $(1,4,13)$. The attention probe samples layers
$\{0,5,10,15,20,25\}$, two heads, 64 queries, and 512 keys per layer in
native token order, then applies a softmax over sampled keys. CogVideoX samples
the conditional slice of joint text--video attention. Wan2.2 samples video
self-attention in the conditional forward pass.

The resolution readout retains switch candidates $\{18,21,24\}$, and the
sparsity readout retains \code{safer1}, \code{keep}, \code{aggr1}, and
\code{aggr2}, mapped to top-$k$ values $0.70$, $0.60$, $0.50$, and $0.40$.
CogVideoX uses calibrated masks for joint attention and preserves its attention
sink. Wan2.2 applies sparse attention to video self-attention on its target
token grid and retains its expanded timestep interface. Dense heads and
attention outside the configured sparse path retain regular execution. The
realized density exposed to rules is the previous fresh step's logged density,
weighted over the monitored video-attention query--key pairs, including dense
heads.

\paragraph{Execution and resolution handoff.}
Both adapters run 50 denoising steps. Steps 0--2 are dense and the prefix
action starts at step 3. At step 14, the frozen readout and program resolve
the effective switch from the capture at step 13, then select reuse with
\code{balanced} as the default. The four windows are
$[3,\tau)$, $[\tau,b(\tau))$, $[b(\tau),40)$, and $[40,50)$, where
$b(\tau)=\min(\max(\tau+5,26),40)$. At a switch, the adapter estimates the
clean latent from the last low-resolution output in the target scheduler's
parameterization, resizes the spatial axes, re-noises it with the seeded
high-resolution noise tensor, and rebuilds the scheduler state and sparse
geometry. The handoff is between low-resolution step $\tau-1$ and
high-resolution step $\tau$.

Prediction reuse operates in the target scheduler's prediction
parameterization. It compares native-grid latent changes with the selected
template threshold and reuse cap. The step-14 probe, capture steps, window
starts, switch and one-step guards, and final step force fresh computation.
The resolution handoff clears the previous cache before the first
high-resolution denoiser call.

\paragraph{Target program updates.}
For each backbone, the reference program uses frozen resolution and sparsity
defaults with \code{balanced} reuse. We evaluate it on 32 in-house calibration
prompts at seed 20260403 and derive candidate density thresholds from the
25th, 50th, and 75th percentiles of finite reference observations at each
decision point. Each backbone receives 32 proposal iterations. A valid
candidate is compared with its parent and the reference on four matched
calibration prompt--seed pairs, then replayed on two additional calibration
inputs if it passes screening. Candidates run complete target trajectories from
the same noise, rebuild windows after switch edits, and recompute later readout
and rule inputs from their own trajectories.

The quality and runtime criteria are the search criteria in
Section~\ref{sec:supp_strategy}. A candidate must satisfy
$\Delta q_6\geq-0.004$, each of aesthetic quality, imaging quality, and
overall consistency must satisfy $\Delta\geq-0.015$, cache fallback must be
zero, and rule overhead must remain below 0.5\% of denoising time. Screening
also requires lower mean denoising time or restored eligibility relative to
the parent. At selection, up to four retained evolved programs and the six
fixed reuse controls are evaluated on a separate 128-prompt in-house panel at
seed 20260403. The fastest qualifying evolved program is frozen for the
benchmark. Calibration, selection, and final VBench prompts are disjoint.

The resulting programs use the same grammar as the primary backbone while
adapting to target feature distributions. Here $d_{13}$ is the density from
the step-13 capture, and $m_{\mathrm C}$ and $m_{\mathrm W}$ are the target
medians from the calibration references.

\begin{table*}[t]
    \centering
    \small
    \caption{Example target-specific program edits. Unmatched windows retain
    the frozen readout action.}
    \label{tab:aux_program_examples}
    \begin{tabularx}{\textwidth}{@{}lYY@{}}
        \toprule
        Decision & CogVideoX-2B & Wan2.2-TI2V-5B \\
        \midrule
        Resolution at step 14 & If $d_{13}\geq m_{\mathrm C}$, set $\tau=24$. & If $d_{13}\geq m_{\mathrm W}$, set $\tau=24$. \\
        Prediction reuse & If the effective switch is 24, use \code{fast}. & If the effective switch is 24, use \code{turbo}. \\
        Transition sparsity & Use \code{safer1}. & Use \code{keep}. \\
        Post-switch sparsity & Use \code{keep}. & Use \code{aggr1}. \\
        \bottomrule
    \end{tabularx}
\end{table*}

\paragraph{Generation and evaluation.}
Table~\ref{tab:aux_protocol} gives the target settings. Native uses full
resolution and dense attention, Sparge uses full resolution and fixed
top-$k=0.50$ on supported attention heads, and CoLE uses the frozen controller
with the selected target program. All three methods are evaluated on the same
946 official VBench
prompts with shared seeds 20260402--20260406. Each method draws initial noise
on its own starting grid, while paired CoLE candidate comparisons share the
low-resolution noise and handoff-noise stream within each prompt--seed pair.
E2E timing starts before text encoding and ends after VAE decoding and
postprocessing, excluding model loading, compilation, warmup, and MP4 writing.
The aggregate rows in Table~\ref{tab:aux_results_supp} reproduce the
results in Table~\ref{tab:auxiliary_results} under these settings.

\begin{table*}[!t]
    \centering
    \scriptsize
    \setlength{\tabcolsep}{3pt}
    \caption{Transfer protocol for the two additional backbones. Dimensions
    use width $\times$ height notation.}
    \label{tab:aux_protocol}
    \begin{tabularx}{\textwidth}{@{}lYY@{}}
        \toprule
        Setting & CogVideoX-2B & Wan2.2-TI2V-5B \\
        \midrule
        Final output & $720\times480$, 49 frames, 8 FPS & $1280\times704$, 121 frames, 24 FPS \\
        Initial CoLE resolution & $528\times352$ & $960\times512$ \\
        Denoising / CFG & 50 steps, CFG 6.0, BF16, static CFG & 50 steps, CFG 5.0, BF16 \\
        Scheduler & DDIM, \code{v\_prediction}, $\eta=0$ & UniPC with flow matching and expanded token timesteps \\
        Native / Sparge shift & SNR 3.0 / 3.0 & Flow 5.0 / 3.0 \\
        CoLE shift & SNR 4.0 $\to$ 3.0 & Flow 7.0 $\to$ 9.0 \\
        Placement & One RTX 5090, GPU resident & One RTX 5090, \code{model\_cpu\_offload} \\
        \bottomrule
    \end{tabularx}
\end{table*}

\begin{table}[t]
    \centering
    \scriptsize
    \setlength{\tabcolsep}{2pt}
    \caption{Additional-backbone results under the transfer protocol.}
    \label{tab:aux_results_supp}
    \begin{tabular}{@{}llrrrrr@{}}
        \toprule
        Backbone & Method & Total & Quality & Semantic & E2E (s) & Speedup \\
        \midrule
        CogVideoX-2B & Native & 78.812 & 81.121 & 69.575 & 69.297 & 1.000$\times$ \\
        & Sparge & 77.960 & 80.650 & 67.204 & 61.010 & 1.136$\times$ \\
        & CoLE & 78.536 & 81.158 & 68.047 & 27.037 & 2.563$\times$ \\
        \midrule
        Wan2.2-TI2V-5B & Native & 83.886 & 85.539 & 77.276 & 415.729 & 1.000$\times$ \\
        & Sparge & 82.170 & 83.892 & 75.281 & 265.913 & 1.563$\times$ \\
        & CoLE & 83.134 & 84.784 & 76.531 & 126.901 & 3.276$\times$ \\
        \bottomrule
    \end{tabular}
\end{table}

Relative to Native, Total decreases by 0.276 points on CogVideoX-2B and
0.752 points on Wan2.2-TI2V-5B. Quality increases by 0.037 points and
Semantic decreases by 1.528 points on CogVideoX-2B. On Wan2.2-TI2V-5B,
Quality and Semantic decrease by 0.755 and 0.745 points, respectively.

\subsection{Prompts and traces for the visual comparison}

Figure~\ref{fig:qualitative_comparison} compares matched generations at frames 0, 40, and 80.
Both CoLE runs switch at step 24 and reuse 22 of 50 denoiser predictions.

\paragraph{Splash progression.}
The prompt is ``Splash of turquoise water in extreme slow motion, alpha
channel included.'' The frames show the crown forming and expanding.
CoLE takes 31.0 seconds E2E ($5.87\times$ faster than Native Wan) with
46.4\% mean attention sparsity.

\paragraph{Style and layout.}
The prompt is ``The bund Shanghai, oil painting.'' The comparison shows
the requested painterly appearance and the arrangement of recognizable
landmarks. CoLE takes 30.7 seconds E2E ($5.92\times$ faster than Native
Wan) with 52.9\% mean attention sparsity.

\section{Mechanism diagnostics}
\label{sec:diagnostics}

\subsection{State-conditioned allocation}

Figure~\ref{fig:shared_controller_mechanism}(a) sweeps switch steps $\{15,18,21,24,27\}$ across
1,000 prompts and averages the best-quality candidate's spatial-information
p95 and mean temporal information by switch. Panels (b--f) use 655 resolution
states and 2,760 sparse states from 937 prompts. Sparse states cover 817
prefix, 680 transition, 667 body, and 596 late windows with positive teacher
weight. We map \code{safer1}, \code{keep}, \code{aggr1}, and \code{aggr2} to
$-1,0,1,2$, respectively, and compare teacher and policy aggressiveness
within each causal window after within-window standardization.

Panels (d--e) replace one input with a compatible donor or mask sample/phase
inputs while holding the remaining inputs fixed. Captures use layers
$\{0,5,10,15,20,25\}$, two heads per layer, 64 queries, and 512 keys.
Table~\ref{tab:coordination_ablation} reports generation quality and latency after retraining the
corresponding controller variants.

Linear probes in panel (f) use ridge regression with prompt-grouped
cross-validation for resolution and a 1,923/409 prompt-held-out split for
sparse states. Standardization is fit on each training partition. We report
$R^2=1-\sum_i(y_i-\hat y_i)^2/\sum_i(y_i-\bar y)^2$ for attention entropy,
latent temporal and spatial variation, and policy margin.

\subsection{Matched joint-edit diagnostic}
\label{sec:supp_joint_edit}

The separate diagnostic in Table~\ref{tab:joint_edit_diagnostic} starts from an earlier
search parent $P$. Edit $A$ chooses switch step 24 when the realized
prefix attention density is at least 0.45. Edit $B$ sets the body sparse
action to \code{aggr1}. The four programs share the base checkpoint, cache
rules, and all parent rules outside the two edits.

\paragraph{Paired execution.}
The in-house panel pairs 128 prompts with three seeds, giving 384 matched
inputs per variant and 1,536 videos. All four variants use the same noise,
GPU, balanced execution order, Wan2.1 settings, and timing boundaries. Each
program rebuilds switch-relative windows and recomputes downstream actions,
including cache refresh and reuse.

\paragraph{Interaction between edits.}
The body edit raises mean $q_6$ by 0.0009 on the parent and by 0.0044
after the switch edit. For any measured quantity $m$, this difference in
the effect of the body edit is
\begin{equation}
    I_m=\bar m_{P+A+B}-\bar m_{P+A}-\bar m_{P+B}+\bar m_P.
    \label{eq:supp_joint_edit_interaction}
\end{equation}
The interaction is $+0.0035$ in $q_6$ and $-0.21$\,s in both denoising
and E2E time.

\section{Controlled search ablations}
\label{sec:supp_search_ablation}

\setlength{\textfloatsep}{5pt plus 1pt minus 1pt}
\setlength{\floatsep}{5pt plus 1pt minus 1pt}
\setlength{\dbltextfloatsep}{5pt plus 1pt minus 1pt}
\setlength{\dblfloatsep}{5pt plus 1pt minus 1pt}

The controlled study in Table~\ref{tab:search_ablation} compares four search arms, S, N, F,
and A, under a shared candidate budget. Each of these arms starts from the
frozen base, fixed \code{balanced} reuse, and an empty rule list. The
supplementary M arm adds measured outcome metrics while using the same action
catalog and panel sizes. All arms use the action catalog in
Tables~\ref{tab:sparse_actions} and~\ref{tab:velocity_cache_actions}.

\subsection{Search, selection, and report panels}

\begin{figure*}[t]
    \centering
    \includegraphics[width=0.94\textwidth]{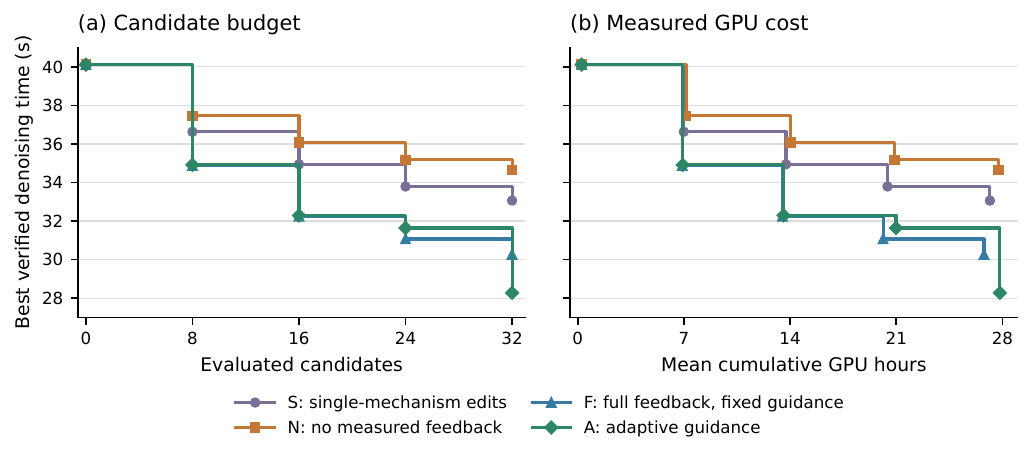}
    \caption{Best verified denoising latency among eligible programs on the
    common panel, averaged across three searches. Panel (a) plots the result
    at each candidate checkpoint. Panel (b) pairs those same latency means
    with the mean cumulative GPU cost through the checkpoint, including
    search, common evaluation, adaptation, and shared references before
    report evaluation. Shared reference costs are divided equally across the
    12 searches. The curves hold the previous result between checkpoints.}
    \label{fig:supp_search_progress}
\end{figure*}

Each main search arm runs three independent 32-candidate searches. Candidate,
checkpoint, and report evaluations use 16 prompts with one seed, 32 prompts
with two seeds, and 64 prompts with three seeds, respectively, as summarized
in Table~\ref{tab:protocol_overview}. We average seeds within each prompt and
then prompts, and report sample standard deviations across searches.
Figure~\ref{fig:supp_search_progress} tracks the best eligible program at
each checkpoint. The M arm follows the same protocol. All panels use the
in-house prompt pool and the Wan2.1 settings in Table~\ref{tab:wan_config};
the clipped $q_6$, feedback, eligibility, timing, and cost conventions follow
Sections~\ref{sec:training},~\ref{sec:supp_strategy}, and~\ref{sec:protocol}.

\subsection{Information and edits available to each arm}

All arms share the action catalog, candidate grammar, parent-selection
procedure, and panel protocol. S restricts each proposal to one mechanism.
N adds joint edits without measured proposer outcomes. M adds measured quality
and latency, F adds state summaries and traces, and A uses F's feedback while
updating proposal guidance.

\begin{table}[t]
    \centering
    \small
    \setlength{\tabcolsep}{2pt}
    \caption{Final report-panel results. Search arms report mean $\pm$ sample
    SD over three searches. Balanced uses the default reuse template. Static
    uses the fastest fixed cache action meeting the common-panel quality
    criteria.}
    \label{tab:supp_search_results}
    \begin{tabular}{@{}lrrr@{}}
        \toprule
        Arm & $q_6\uparrow$ & \shortstack{Denoising\\(s)$\downarrow$} & \shortstack{E2E\\(s)$\downarrow$} \\
        \midrule
        Balanced & 0.84800 & 40.17 & 43.31 \\
        Static & 0.84640 & 30.87 & 33.98 \\
        \midrule
        S & $0.84680\pm0.00026$ & $33.22\pm0.36$ & $36.32\pm0.35$ \\
        N & $0.84590\pm0.00035$ & $34.85\pm0.40$ & $37.98\pm0.42$ \\
        M & $0.84660\pm0.00036$ & $32.07\pm0.37$ & $35.18\pm0.40$ \\
        F & $0.84710\pm0.00020$ & $30.44\pm0.31$ & $33.53\pm0.28$ \\
        \rowcolor{gray!10}
        A & $0.84690\pm0.00030$ & $28.44\pm0.27$ & $31.56\pm0.32$ \\
        \bottomrule
    \end{tabular}
\end{table}

\paragraph{Outcome metrics and trajectory feedback.}
Supplying outcome metrics reduces denoising time from N's 34.85 to M's
32.07 seconds (7.98\%) and raises $q_6$ by 0.0007
(Table~\ref{tab:supp_search_results}). Adding trajectory feedback reduces
denoising time to F's 30.44 seconds (5.08\%) and raises $q_6$ by another
0.0005. Relative to the best feasible static cache, A reduces denoising
time by 7.87\% and E2E time by 7.12\%, with a $q_6$ increase of 0.0005.

\begin{table}[t]
    \centering
    \small
    \setlength{\tabcolsep}{3pt}
    \caption{Report-panel quality differences from balanced, averaged across
    searches and expressed in normalized 0--1 score units.}
    \label{tab:supp_search_guards}
    \begin{tabular}{@{}lrrrr@{}}
        \toprule
        Arm & $\Delta q_6$ & $\Delta$Aesthetic & $\Delta$Imaging & $\Delta$Overall \\
        \midrule
        S & $-0.0012$ & $-0.0012$ & $-0.0040$ & $-0.0025$ \\
        N & $-0.0021$ & $-0.0034$ & $-0.0060$ & $-0.0065$ \\
        M & $-0.0014$ & $-0.0020$ & $-0.0044$ & $-0.0045$ \\
        F & $-0.0009$ & $-0.0012$ & $-0.0030$ & $-0.0020$ \\
        A & $-0.0011$ & $-0.0015$ & $-0.0036$ & $-0.0025$ \\
        \bottomrule
    \end{tabular}
\end{table}

\paragraph{Quality and candidate behavior.}
Adding trajectory feedback (M to F) increases the number of proposals that
meet the quality criteria and reduce latency from 30 to 42 out of 96.
Proposals that execute the same actions as their parent fall from 13 to 6
(Table~\ref{tab:supp_candidate_behavior}). On the report panel, the mean
quality differences from balanced fall within the selection tolerances
(Table~\ref{tab:supp_search_guards}). Dynamic rates are 0.4688 for balanced
and 0.4670, 0.4497, 0.4601, 0.4653, and 0.4635 for S, N, M, F, and A.

\begin{table}[t]
    \centering
    \small
    \setlength{\tabcolsep}{5pt}
    \caption{Candidate behavior on the search panel, pooled over 96 evaluations
    per arm. Latency improvements are measured against the candidate's parent.
    Quality feasibility uses the balanced reference.}
    \label{tab:supp_candidate_behavior}
    \begin{tabular}{@{}lrrr@{}}
        \toprule
        Arm & \shortstack{Quality\\feasible} & \shortstack{Actions\\unchanged} & \shortstack{Feasible\\and faster} \\
        \midrule
        S & 63 & 18 & 24 \\
        N & 39 & 24 & 12 \\
        M & 60 & 13 & 30 \\
        F & 78 & 6 & 42 \\
        A & 81 & 5 & 48 \\
        \bottomrule
    \end{tabular}
\end{table}

\subsection{Search progress and budget controls}

\paragraph{Edit cap.}
Adding, deleting, or replacing a rule counts as one edit. Across three
32-candidate searches, S and F use 96 and 168 edits, respectively. Under
a 32-edit cap per search, S reaches 33.06 seconds of common-panel denoising
at 32 candidates and 32 edits. F reaches 32.24 seconds at the
16-candidate checkpoint with 28 edits (2.48\% lower).

\paragraph{Adaptive-search budget.}
A proposes a guidance revision after candidate 20. Candidates 21--28
compare two versions across two tasks, two candidates per task and version,
starting from the same archive and using the same 16-input search panel.
Each version's selected solution per task is graded on four additional
inputs, for 16 grading videos per search. The eight comparison candidates
enter the shared archive. Candidates 29--32 use the selected guidance.

\paragraph{Equal GPU cap.}
In an additional comparison, each independent search in F and A receives
a budget of 28 GPU-hours before report evaluation. Under this cap, fixed
guidance (F) reaches 29.96 seconds of mean denoising time on the common
panel after 34 candidates. Adaptive guidance (A) reaches 28.27 seconds
after 32 candidates, a 5.64\% reduction. Both arms evaluate four nonzero
checkpoints.

The S/N/F/A campaign used approximately 410 GPU-hours of occupied device time
across 12 searches, including startup, scoring, and resident waiting. The M arm
is reported separately from this four-arm campaign.
It evaluated 11,848 videos and used 462 language-model responses.

% \FloatBarrier

\end{document}